\documentclass[11pt,letterpaper]{article}

\usepackage[margin=1in]{geometry}
\usepackage[T1]{fontenc}
\usepackage{newtxtext}
\ifdefined\pdfmapfile\pdfmapfile{=newtx.map}\fi
\usepackage{amsmath,amssymb,amsthm,mathtools,bm}
\usepackage{graphicx,subcaption,booktabs,multirow}
\usepackage{algorithm,algorithmic,float}
\usepackage{enumitem,microtype,nicefrac,pifont}
\usepackage[round,authoryear]{natbib}
\usepackage{xcolor}
\definecolor{linkblue}{HTML}{204B71}
\usepackage[colorlinks,allcolors=linkblue,hypertexnames=false]{hyperref}
\hypersetup{pdftitle={Linear-Time Generative Inference in Neural Probabilistic Circuits},pdflang={en-US}}

\setlist{nosep,topsep=5pt,itemsep=3pt}
\allowdisplaybreaks[1]

\newcommand{\independent}{\perp\mkern-9.5mu\perp}
\newtheorem{theorem}{Theorem}

\newtheorem{assumption}{Assumption}
\newtheorem{remark}{Remark}
\newtheorem*{theorem*}{Theorem}
\newtheorem*{proposition*}{Proposition}
\newtheorem*{corollary*}{Corollary}
\newtheorem*{lemma*}{Lemma}

\DeclareMathOperator{\E}{\mathbb{E}}

\title{\huge\bfseries Linear-Time Generative Inference\\ in Neural Probabilistic Circuits}
\hypersetup{pdfauthor={Ashutosh Sharma, Tianbai Yu, Weixin Chen, Han Zhao}}
\author{
  \begin{tabular}{@{}c@{\hspace{1em}}c@{\hspace{1em}}c@{\hspace{1em}}c@{}}
    Ashutosh Sharma & Tianbai Yu & Weixin Chen & Han Zhao \\[2pt]
    \footnotesize\href{mailto:sharma96@illinois.edu}{\texttt{sharma96@illinois.edu}} &
    \footnotesize\href{mailto:tianbai2@illinois.edu}{\texttt{tianbai2@illinois.edu}} &
    \footnotesize\href{mailto:weixinc2@illinois.edu}{\texttt{weixinc2@illinois.edu}} &
    \footnotesize\href{mailto:hanzhao@illinois.edu}{\texttt{hanzhao@illinois.edu}} \\[7pt]
    \multicolumn{4}{c}{\normalsize University of Illinois Urbana-Champaign}
  \end{tabular}
}
}
\date{}

\newcommand{\npcNSeeds}{three}
\newcommand{\npcNDatasets}{six}

\newcommand{\npcNMcSeeds}{three}

\newcommand{\npcEnumAwa}{82.11}

\newcommand{\npcMatchedSmallKN}{four}
\newcommand{\npcMatchedSmallKMaxAbs}{2.29}

\newcommand{\npcObjExactAwa}{87.15}
\newcommand{\npcObjEnumAwa}{79.09}

\newcommand{\npcObjMatchedEnumAwa}{89.44}

\newcommand{\npcSpeedupCub}{508}

\newcommand{\npcSpeedupSun}{478}

\newcommand{\npcGenTimeMin}{0.041}
\newcommand{\npcGenTimeMax}{0.255}

\newcommand{\npcTimingBatch}{sixty-four}

\newcommand{\npcEvalBatchSmall}{sixty-four}
\newcommand{\npcEvalBatchLarge}{thirty-two}

\newcommand{\npcCelebaGroupValues}{mouth (mouth slightly open, smiling), face (high cheekbones, oval face), cosmetic (heavy makeup, wearing lipstick), hair (wavy hair) and appearance (attractive)}
\newcommand{\npcCelebaNAttrs}{eight}

\newcommand{\npcEnumOverGenMin}{0.31}
\newcommand{\npcEnumOverGenMax}{0.72}
\newcommand{\npcEnumFeasibleNds}{four}

\newcommand{\npcEnumSplitClause}{less on all of them}

\newcommand{\npcSplitTrainPct}{80}
\newcommand{\npcSplitValPct}{10}
\newcommand{\npcSplitTestPct}{10}

\newcommand{\npcSplitSunTrainPct}{86}
\newcommand{\npcSplitSunValPct}{7}
\newcommand{\npcSplitSunTestPct}{7}
\newcommand{\npcSplitCubValOfTrainval}{10}

\newcommand{\npcPubLitMaxGroupsImage}{eight}

\newcommand{\npcAttrBeforeSun}{96.0}

\newcommand{\npcAttrAfterSun}{94.2}

\newcommand{\npcObjVerifyCondSamples}{ten}

\newcommand{\npcHoeffEps}{0.20}
\newcommand{\npcHoeffDelta}{0.05}

\newcommand{\npcHoeffFloor}{100}

\newcommand{\npcHoeffTightEps}{0.01}
\newcommand{\npcHoeffTightMin}{33{,}167}
\newcommand{\npcHoeffTightMax}{51{,}320}

\newcommand{\npcSunAnnThreshold}{1/3}

\newcommand{\npcVerifyMaxAbs}{1.91\times 10^{-5}}

\newcommand{\npcAblParityTol}{0.5}
\newcommand{\npcAblSeed}{42}
\newcommand{\npcAblNoParityAwa}{50}

\newcommand{\npcAblSstarCeleba}{25}

\newcommand{\npcAblRatioCeleba}{4.6}
\newcommand{\npcAblMargRatioCeleba}{3.6}

\newcommand{\npcAblNoParityCub}{100}

\newcommand{\npcAblNoParitySun}{500}

\newcommand{\npcAblBatch}{16}

\newcommand{\npcKMnist}{2}

\newcommand{\npcKCeleba}{5}
\newcommand{\npcCCeleba}{127}

\newcommand{\npcKCub}{112}

\newcommand{\npcProdCub}{2^{112}}
\newcommand{\npcKSun}{102}

\newcommand{\npcProdSun}{2^{102}}
\newcommand{\npcNTrainMnist}{28{,}000}
\newcommand{\npcNValMnist}{3{,}500}
\newcommand{\npcNTestMnist}{3{,}500}
\newcommand{\npcNTrainGtsrb}{31{,}367}
\newcommand{\npcNValGtsrb}{3{,}921}
\newcommand{\npcNTestGtsrb}{3{,}921}
\newcommand{\npcNTrainAwa}{29{,}857}
\newcommand{\npcNValAwa}{3{,}732}
\newcommand{\npcNTestAwa}{3{,}733}
\newcommand{\npcNTrainCeleba}{162{,}079}
\newcommand{\npcNValCeleba}{20{,}260}
\newcommand{\npcNTestCeleba}{20{,}260}
\newcommand{\npcNTrainCub}{5{,}395}
\newcommand{\npcNValCub}{599}
\newcommand{\npcNTestCub}{5{,}794}
\newcommand{\npcNTrainSun}{12{,}332}
\newcommand{\npcNValSun}{1{,}004}
\newcommand{\npcNTestSun}{1{,}004}

\newcommand{\npcCardMaxMnist}{10}

\newcommand{\npcCardWordsGtsrb}{3, 4, 26 and 10}

\newcommand{\npcCardWordsAwa}{9, 6, 9 and 7}

\newcommand{\npcCardWordsCeleba}{3, 3, 3, 2 and 2}

\newcommand{\npcCardMaxCub}{2}

\newcommand{\npcCardMaxSun}{2}

\newcommand{\npcKMin}{2}
\newcommand{\npcKMax}{112}

\newcommand{\npcSmallKNds}{four}

\newcommand{\npcBlCubValidation}{Validation uses the same crop.}

\newcommand{\npcPubKohCubAttrShared}{106}

\newcommand{\npcBdLhsMnist}{0.011}
\newcommand{\npcBdFMnist}{0.011}
\newcommand{\npcBdEcMnist}{0.001}
\newcommand{\npcBdFyMnist}{0.011}
\newcommand{\npcBdRhsMnist}{0.011}
\newcommand{\npcBdRhsYMnist}{0.011}
\newcommand{\npcBdCoverMnist}{1.000}
\newcommand{\npcBcEcMnist}{0.001}
\newcommand{\npcBcAccMnist}{100.0}
\newcommand{\npcBcCertMnist}{100.0}

\newcommand{\npcBvCleanNpcMnist}{99.0}
\newcommand{\npcBvMissNpcMnist}{9.8}
\newcommand{\npcBvCorrNpcMnist}{100.0}
\newcommand{\npcBvHalfNpcMnist}{99.5}
\newcommand{\npcBaCircMnist}{10.1}
\newcommand{\npcBaPriorMnist}{10.9}
\newcommand{\npcBaBalCircMnist}{10.1}
\newcommand{\npcBaBalPriorMnist}{10.0}
\newcommand{\npcBvCeilMnist}{10.5}
\newcommand{\npcBvCeilRecMnist}{10.6}

\newcommand{\npcBvCleanJointMnist}{98.9}
\newcommand{\npcBvMissJointMnist}{52.1}
\newcommand{\npcBvCorrJointMnist}{7.1}
\newcommand{\npcBvHalfJointMnist}{22.9}
\newcommand{\npcBvCleanSeqMnist}{98.6}
\newcommand{\npcBvMissSeqMnist}{16.8}
\newcommand{\npcBvCorrSeqMnist}{100.0}
\newcommand{\npcBvHalfSeqMnist}{99.2}
\newcommand{\npcBvCleanIndMnist}{98.8}
\newcommand{\npcBvMissIndMnist}{10.7}
\newcommand{\npcBvCorrIndMnist}{100.0}
\newcommand{\npcBvHalfIndMnist}{99.4}
\newcommand{\npcCalGenRawMnist}{0.81}
\newcommand{\npcCalGenTempMnist}{0.49}
\newcommand{\npcCalDiscRawMnist}{0.82}
\newcommand{\npcCalDiscTempMnist}{0.46}
\newcommand{\npcCalOwnRawMnist}{0.94}
\newcommand{\npcCalOwnTempMnist}{0.50}

\newcommand{\npcRwAttrPiMnist}{99.5}
\newcommand{\npcRwAttrQMnist}{99.5}
\newcommand{\npcRwTvMnist}{0.0}
\newcommand{\npcRwJointTvMnist}{0.1}
\newcommand{\npcRwPredTvMnist}{0.1}
\newcommand{\npcRwCertMnist}{99.9}

\newcommand{\npcRwDisMnist}{0.1}
\newcommand{\npcRwGenRightMnist}{47.2}
\newcommand{\npcRwDiscRightMnist}{44.4}
\newcommand{\npcJtLlOursMnist}{-4.75}
\newcommand{\npcJtLjOursMnist}{-4.75}
\newcommand{\npcJtLcOursMnist}{-0.00}
\newcommand{\npcJtMissOursMnist}{9.8}
\newcommand{\npcJtLlEnumMnist}{-4.77}
\newcommand{\npcJtLjEnumMnist}{-4.77}
\newcommand{\npcJtLcEnumMnist}{-0.00}
\newcommand{\npcJtMissEnumMnist}{10.3}
\newcommand{\npcJtLlSampMnist}{-4.75}
\newcommand{\npcJtLjSampMnist}{-4.75}
\newcommand{\npcJtLcSampMnist}{-0.00}
\newcommand{\npcJtMissSampMnist}{10.1}
\newcommand{\npcJtLlStageTwoMnist}{-4.75}
\newcommand{\npcJtLjStageTwoMnist}{-4.75}
\newcommand{\npcJtLcStageTwoMnist}{-0.00}
\newcommand{\npcJtMissStageTwoMnist}{9.9}
\newcommand{\npcBdLhsGtsrb}{0.001}
\newcommand{\npcBdFGtsrb}{0.001}
\newcommand{\npcBdEcGtsrb}{0.000}
\newcommand{\npcBdFyGtsrb}{0.001}
\newcommand{\npcBdRhsGtsrb}{0.001}
\newcommand{\npcBdRhsYGtsrb}{0.001}
\newcommand{\npcBdCoverGtsrb}{1.000}
\newcommand{\npcBcEcGtsrb}{0.000}
\newcommand{\npcBcAccGtsrb}{100.0}
\newcommand{\npcBcCertGtsrb}{100.0}

\newcommand{\npcBvCleanNpcGtsrb}{99.9}
\newcommand{\npcBvMissNpcGtsrb}{50.8}
\newcommand{\npcBvCorrNpcGtsrb}{100.0}
\newcommand{\npcBvHalfNpcGtsrb}{100.0}
\newcommand{\npcBaCircGtsrb}{71.0}
\newcommand{\npcBaPriorGtsrb}{60.4}
\newcommand{\npcBaBalCircGtsrb}{43.5}
\newcommand{\npcBaBalPriorGtsrb}{18.0}
\newcommand{\npcBvCeilGtsrb}{58.2}
\newcommand{\npcBvCeilRecGtsrb}{58.2}

\newcommand{\npcBvCleanJointGtsrb}{99.9}
\newcommand{\npcBvMissJointGtsrb}{70.2}
\newcommand{\npcBvCorrJointGtsrb}{10.4}
\newcommand{\npcBvHalfJointGtsrb}{63.0}
\newcommand{\npcBvCleanSeqGtsrb}{99.7}
\newcommand{\npcBvMissSeqGtsrb}{58.2}
\newcommand{\npcBvCorrSeqGtsrb}{87.8}
\newcommand{\npcBvHalfSeqGtsrb}{93.4}
\newcommand{\npcBvCleanIndGtsrb}{99.8}
\newcommand{\npcBvMissIndGtsrb}{56.6}
\newcommand{\npcBvCorrIndGtsrb}{100.0}
\newcommand{\npcBvHalfIndGtsrb}{99.9}
\newcommand{\npcCalGenRawGtsrb}{0.05}
\newcommand{\npcCalGenTempGtsrb}{0.05}
\newcommand{\npcCalDiscRawGtsrb}{0.08}
\newcommand{\npcCalDiscTempGtsrb}{0.05}
\newcommand{\npcCalOwnRawGtsrb}{0.10}
\newcommand{\npcCalOwnTempGtsrb}{0.06}

\newcommand{\npcRwAttrPiGtsrb}{100.0}
\newcommand{\npcRwAttrQGtsrb}{100.0}
\newcommand{\npcRwTvGtsrb}{0.0}
\newcommand{\npcRwJointTvGtsrb}{0.0}
\newcommand{\npcRwPredTvGtsrb}{0.0}
\newcommand{\npcRwCertGtsrb}{100.0}

\newcommand{\npcRwDisGtsrb}{0.0}

\newcommand{\npcJtLlOursGtsrb}{-3.76}
\newcommand{\npcJtLjOursGtsrb}{-3.76}
\newcommand{\npcJtLcOursGtsrb}{-0.00}
\newcommand{\npcJtMissOursGtsrb}{50.8}
\newcommand{\npcJtLlEnumGtsrb}{-3.76}
\newcommand{\npcJtLjEnumGtsrb}{-3.76}
\newcommand{\npcJtLcEnumGtsrb}{-0.00}
\newcommand{\npcJtMissEnumGtsrb}{50.2}
\newcommand{\npcJtLlSampGtsrb}{-3.76}
\newcommand{\npcJtLjSampGtsrb}{-3.76}
\newcommand{\npcJtLcSampGtsrb}{-0.00}
\newcommand{\npcJtMissSampGtsrb}{49.7}
\newcommand{\npcJtLlStageTwoGtsrb}{-3.76}
\newcommand{\npcJtLjStageTwoGtsrb}{-3.77}
\newcommand{\npcJtLcStageTwoGtsrb}{-0.00}
\newcommand{\npcJtMissStageTwoGtsrb}{49.8}
\newcommand{\npcBdLhsAwa}{0.374}
\newcommand{\npcBdFAwa}{0.752}
\newcommand{\npcBdEcAwa}{0.446}
\newcommand{\npcBdFyAwa}{0.325}
\newcommand{\npcBdRhsAwa}{1.198}
\newcommand{\npcBdRhsYAwa}{0.771}
\newcommand{\npcBdCoverAwa}{0.999}

\newcommand{\npcBvCleanNpcAwa}{87.2}
\newcommand{\npcBvMissNpcAwa}{40.4}
\newcommand{\npcBvCorrNpcAwa}{81.7}
\newcommand{\npcBvHalfNpcAwa}{74.4}
\newcommand{\npcBaCircAwa}{74.4}
\newcommand{\npcBaPriorAwa}{70.6}
\newcommand{\npcBaBalCircAwa}{20.2}
\newcommand{\npcBaBalPriorAwa}{13.3}
\newcommand{\npcBvCeilAwa}{83.9}
\newcommand{\npcBvCeilRecAwa}{23.6}

\newcommand{\npcBvCleanJointAwa}{91.9}
\newcommand{\npcBvMissJointAwa}{53.9}
\newcommand{\npcBvCorrJointAwa}{25.5}
\newcommand{\npcBvHalfJointAwa}{52.7}
\newcommand{\npcBvCleanSeqAwa}{87.8}
\newcommand{\npcBvMissSeqAwa}{46.5}
\newcommand{\npcBvCorrSeqAwa}{99.9}
\newcommand{\npcBvHalfSeqAwa}{94.7}
\newcommand{\npcBvCleanIndAwa}{30.4}
\newcommand{\npcBvMissIndAwa}{13.5}
\newcommand{\npcBvCorrIndAwa}{100.0}
\newcommand{\npcBvHalfIndAwa}{71.1}
\newcommand{\npcCalGenRawAwa}{11.95}
\newcommand{\npcCalGenTempAwa}{4.81}
\newcommand{\npcCalDiscRawAwa}{19.26}
\newcommand{\npcCalDiscTempAwa}{9.36}
\newcommand{\npcCalOwnRawAwa}{13.35}
\newcommand{\npcCalOwnTempAwa}{3.62}

\newcommand{\npcRwAttrPiAwa}{97.9}
\newcommand{\npcRwAttrQAwa}{97.9}
\newcommand{\npcRwTvAwa}{21.8}
\newcommand{\npcRwJointTvAwa}{61.1}
\newcommand{\npcRwPredTvAwa}{21.7}

\newcommand{\npcRwDisAwa}{12.1}
\newcommand{\npcRwGenRightAwa}{50.6}
\newcommand{\npcRwDiscRightAwa}{11.8}
\newcommand{\npcJtLlOursAwa}{-2.54}
\newcommand{\npcJtLjOursAwa}{-3.94}
\newcommand{\npcJtLcOursAwa}{-1.40}
\newcommand{\npcJtMissOursAwa}{40.4}
\newcommand{\npcJtLlEnumAwa}{-2.40}
\newcommand{\npcJtLjEnumAwa}{-3.93}
\newcommand{\npcJtLcEnumAwa}{-1.53}
\newcommand{\npcJtMissEnumAwa}{29.7}
\newcommand{\npcJtLlSampAwa}{-2.41}
\newcommand{\npcJtLjSampAwa}{-3.92}
\newcommand{\npcJtLcSampAwa}{-1.51}
\newcommand{\npcJtMissSampAwa}{30.5}
\newcommand{\npcJtLlStageTwoAwa}{-2.33}
\newcommand{\npcJtLjStageTwoAwa}{-3.93}
\newcommand{\npcJtLcStageTwoAwa}{-1.60}
\newcommand{\npcJtMissStageTwoAwa}{21.5}
\newcommand{\npcBdLhsCeleba}{0.705}
\newcommand{\npcBdFCeleba}{0.688}
\newcommand{\npcBdEcCeleba}{0.524}
\newcommand{\npcBdFyCeleba}{0.607}
\newcommand{\npcBdRhsCeleba}{1.213}
\newcommand{\npcBdRhsYCeleba}{1.131}
\newcommand{\npcBdCoverCeleba}{1.000}
\newcommand{\npcBcEcCeleba}{0.593}
\newcommand{\npcBcAccCeleba}{67.1}
\newcommand{\npcBcCertCeleba}{30.4}

\newcommand{\npcBvCleanNpcCeleba}{34.6}
\newcommand{\npcBvMissNpcCeleba}{22.9}
\newcommand{\npcBvCorrNpcCeleba}{67.1}
\newcommand{\npcBvHalfNpcCeleba}{51.4}
\newcommand{\npcBaCircCeleba}{57.8}
\newcommand{\npcBaPriorCeleba}{52.9}
\newcommand{\npcBaBalCircCeleba}{50.0}
\newcommand{\npcBaBalPriorCeleba}{40.0}
\newcommand{\npcBvCeilCeleba}{41.1}
\newcommand{\npcBvCeilRecCeleba}{23.8}

\newcommand{\npcBvCleanJointCeleba}{36.8}
\newcommand{\npcBvMissJointCeleba}{18.2}
\newcommand{\npcBvCorrJointCeleba}{80.7}
\newcommand{\npcBvHalfJointCeleba}{57.6}
\newcommand{\npcBvCleanSeqCeleba}{37.8}
\newcommand{\npcBvMissSeqCeleba}{12.7}
\newcommand{\npcBvCorrSeqCeleba}{68.0}
\newcommand{\npcBvHalfSeqCeleba}{49.0}
\newcommand{\npcBvCleanIndCeleba}{34.2}
\newcommand{\npcBvMissIndCeleba}{19.3}
\newcommand{\npcBvCorrIndCeleba}{83.7}
\newcommand{\npcBvHalfIndCeleba}{58.5}
\newcommand{\npcCalGenRawCeleba}{4.30}
\newcommand{\npcCalGenTempCeleba}{3.51}
\newcommand{\npcCalDiscRawCeleba}{6.47}
\newcommand{\npcCalDiscTempCeleba}{3.06}
\newcommand{\npcCalOwnRawCeleba}{5.96}
\newcommand{\npcCalOwnTempCeleba}{3.30}

\newcommand{\npcRwAttrPiCeleba}{85.3}
\newcommand{\npcRwAttrQCeleba}{85.5}
\newcommand{\npcRwTvCeleba}{5.0}
\newcommand{\npcRwJointTvCeleba}{18.4}
\newcommand{\npcRwPredTvCeleba}{9.0}

\newcommand{\npcRwDisCeleba}{14.0}
\newcommand{\npcRwGenRightCeleba}{17.6}
\newcommand{\npcRwDiscRightCeleba}{19.1}
\newcommand{\npcJtLlOursCeleba}{-5.43}
\newcommand{\npcJtLjOursCeleba}{-7.12}
\newcommand{\npcJtLcOursCeleba}{-1.70}
\newcommand{\npcJtMissOursCeleba}{22.9}
\newcommand{\npcJtLlEnumCeleba}{-5.43}
\newcommand{\npcJtLjEnumCeleba}{-7.14}
\newcommand{\npcJtLcEnumCeleba}{-1.71}
\newcommand{\npcJtMissEnumCeleba}{23.0}
\newcommand{\npcJtLlSampCeleba}{-5.42}
\newcommand{\npcJtLjSampCeleba}{-7.13}
\newcommand{\npcJtLcSampCeleba}{-1.71}
\newcommand{\npcJtMissSampCeleba}{23.1}
\newcommand{\npcJtLlStageTwoCeleba}{-5.51}
\newcommand{\npcJtLjStageTwoCeleba}{-7.48}
\newcommand{\npcJtLcStageTwoCeleba}{-1.97}
\newcommand{\npcJtMissStageTwoCeleba}{23.0}
\newcommand{\npcBdLhsCub}{0.762}
\newcommand{\npcBdFCub}{1.000}
\newcommand{\npcBdEcCub}{0.001}
\newcommand{\npcBdFyCub}{0.762}
\newcommand{\npcBdRhsCub}{1.001}
\newcommand{\npcBdRhsYCub}{0.763}
\newcommand{\npcBdCoverCub}{0.001}
\newcommand{\npcBcEcCub}{0.715}
\newcommand{\npcBcAccCub}{72.5}
\newcommand{\npcBcCertCub}{13.8}

\newcommand{\npcBvCleanNpcCub}{79.2}
\newcommand{\npcBvMissNpcCub}{47.9}
\newcommand{\npcBvCorrNpcCub}{72.5}
\newcommand{\npcBvHalfNpcCub}{77.3}
\newcommand{\npcBaCircCub}{79.2}
\newcommand{\npcBaPriorCub}{78.2}
\newcommand{\npcBaBalCircCub}{57.0}
\newcommand{\npcBaBalPriorCub}{50.0}
\newcommand{\npcBvCeilCub}{95.1}
\newcommand{\npcBvCeilRecCub}{55.9}

\newcommand{\npcBvCleanJointCub}{81.7}
\newcommand{\npcBvMissJointCub}{71.4}
\newcommand{\npcBvCorrJointCub}{1.9}
\newcommand{\npcBvHalfJointCub}{43.8}
\newcommand{\npcBvCleanSeqCub}{69.7}
\newcommand{\npcBvMissSeqCub}{29.6}
\newcommand{\npcBvCorrSeqCub}{84.4}
\newcommand{\npcBvHalfSeqCub}{77.7}
\newcommand{\npcBvCleanIndCub}{56.8}
\newcommand{\npcBvMissIndCub}{31.9}
\newcommand{\npcBvCorrIndCub}{99.5}
\newcommand{\npcBvHalfIndCub}{94.0}
\newcommand{\npcCalGenRawCub}{54.27}
\newcommand{\npcCalGenTempCub}{3.67}
\newcommand{\npcCalDiscRawCub}{54.60}
\newcommand{\npcCalDiscTempCub}{4.31}
\newcommand{\npcCalOwnRawCub}{2.06}
\newcommand{\npcCalOwnTempCub}{2.16}

\newcommand{\npcRwAttrPiCub}{82.3}
\newcommand{\npcRwAttrQCub}{82.4}
\newcommand{\npcRwTvCub}{2.8}
\newcommand{\npcRwJointTvCub}{71.5}
\newcommand{\npcRwPredTvCub}{12.0}

\newcommand{\npcRwDisCub}{15.3}
\newcommand{\npcRwGenRightCub}{38.4}
\newcommand{\npcRwDiscRightCub}{21.7}
\newcommand{\npcJtLlOursCub}{-58.75}
\newcommand{\npcJtLjOursCub}{-63.74}
\newcommand{\npcJtLcOursCub}{-5.00}
\newcommand{\npcJtMissOursCub}{47.9}
\newcommand{\npcJtLlEnumCub}{n/a}
\newcommand{\npcJtLjEnumCub}{n/a}
\newcommand{\npcJtLcEnumCub}{n/a}
\newcommand{\npcJtMissEnumCub}{n/a}
\newcommand{\npcJtLlSampCub}{-57.93}
\newcommand{\npcJtLjSampCub}{-63.37}
\newcommand{\npcJtLcSampCub}{-5.44}
\newcommand{\npcJtMissSampCub}{53.9}
\newcommand{\npcJtLlStageTwoCub}{-57.55}
\newcommand{\npcJtLjStageTwoCub}{-62.70}
\newcommand{\npcJtLcStageTwoCub}{-5.14}
\newcommand{\npcJtMissStageTwoCub}{29.3}
\newcommand{\npcBdLhsSun}{0.988}
\newcommand{\npcBdFSun}{0.996}
\newcommand{\npcBdEcSun}{0.265}
\newcommand{\npcBdFySun}{0.983}
\newcommand{\npcBdRhsSun}{1.262}
\newcommand{\npcBdRhsYSun}{1.249}
\newcommand{\npcBdCoverSun}{0.270}
\newcommand{\npcBcEcSun}{0.978}
\newcommand{\npcBcAccSun}{5.1}
\newcommand{\npcBcCertSun}{0.1}

\newcommand{\npcBvCleanNpcSun}{32.2}
\newcommand{\npcBvMissNpcSun}{6.9}
\newcommand{\npcBvCorrNpcSun}{5.1}
\newcommand{\npcBvHalfNpcSun}{8.4}
\newcommand{\npcBaCircSun}{94.7}
\newcommand{\npcBaPriorSun}{93.6}
\newcommand{\npcBaBalCircSun}{54.7}
\newcommand{\npcBaBalPriorSun}{50.7}
\newcommand{\npcBvCeilSun}{20.9}
\newcommand{\npcBvCeilRecSun}{2.3}

\newcommand{\npcBvCleanJointSun}{47.3}
\newcommand{\npcBvMissJointSun}{26.4}
\newcommand{\npcBvCorrJointSun}{0.5}
\newcommand{\npcBvHalfJointSun}{9.8}
\newcommand{\npcBvCleanSeqSun}{33.8}
\newcommand{\npcBvMissSeqSun}{6.7}
\newcommand{\npcBvCorrSeqSun}{2.0}
\newcommand{\npcBvHalfSeqSun}{6.4}
\newcommand{\npcBvCleanIndSun}{7.5}
\newcommand{\npcBvMissIndSun}{2.7}
\newcommand{\npcBvCorrIndSun}{5.4}
\newcommand{\npcBvHalfIndSun}{6.1}
\newcommand{\npcCalGenRawSun}{30.93}
\newcommand{\npcCalGenTempSun}{15.27}
\newcommand{\npcCalDiscRawSun}{11.10}
\newcommand{\npcCalDiscTempSun}{4.66}
\newcommand{\npcCalOwnRawSun}{3.92}
\newcommand{\npcCalOwnTempSun}{2.90}

\newcommand{\npcRwAttrPiSun}{94.2}
\newcommand{\npcRwAttrQSun}{95.0}
\newcommand{\npcRwTvSun}{4.9}
\newcommand{\npcRwJointTvSun}{88.6}
\newcommand{\npcRwPredTvSun}{32.1}

\newcommand{\npcRwMarginMedSun}{0.002}
\newcommand{\npcRwDrawsSun}{4096}
\newcommand{\npcRwDisSun}{84.4}
\newcommand{\npcRwGenRightSun}{28.0}
\newcommand{\npcRwDiscRightSun}{6.4}
\newcommand{\npcJtLlOursSun}{-16.09}
\newcommand{\npcJtLjOursSun}{-20.85}
\newcommand{\npcJtLcOursSun}{-4.76}
\newcommand{\npcJtMissOursSun}{6.9}
\newcommand{\npcJtLlEnumSun}{n/a}
\newcommand{\npcJtLjEnumSun}{n/a}
\newcommand{\npcJtLcEnumSun}{n/a}
\newcommand{\npcJtMissEnumSun}{n/a}
\newcommand{\npcJtLlSampSun}{-16.64}
\newcommand{\npcJtLjSampSun}{-22.20}
\newcommand{\npcJtLcSampSun}{-5.57}
\newcommand{\npcJtMissSampSun}{7.6}
\newcommand{\npcJtLlStageTwoSun}{-15.66}
\newcommand{\npcJtLjStageTwoSun}{-20.34}
\newcommand{\npcJtLcStageTwoSun}{-4.68}
\newcommand{\npcJtMissStageTwoSun}{2.8}
\newcommand{\npcFtTenGen}{87.02}

\newcommand{\npcScaleCubUnitGap}{-1.06}

\newcommand{\npcScaleCubLearnedGap}{0.93}

\newcommand{\npcScaleCubGenEffect}{9.77}
\newcommand{\npcScaleCubGenMin}{6.50}
\newcommand{\npcScaleCubGenMax}{7.36}
\newcommand{\npcScaleCubDiscEffect}{7.78}
\newcommand{\npcScaleCubDiscMin}{3.59}
\newcommand{\npcScaleCubDiscMax}{4.04}

\newcommand{\npcScaleSunUnitGap}{-1.65}

\newcommand{\npcScaleSunLearnedGap}{3.19}

\newcommand{\npcScaleSunGenEffect}{18.29}
\newcommand{\npcScaleSunGenMin}{40.60}
\newcommand{\npcScaleSunGenMax}{75.24}
\newcommand{\npcScaleSunDiscEffect}{13.46}
\newcommand{\npcScaleSunDiscMin}{35.15}
\newcommand{\npcScaleSunDiscMax}{57.65}

\begin{document}

\maketitle

\begin{abstract}
\setlength{\parfillskip}{0pt plus 0.75\linewidth}
\noindent Neural probabilistic circuits (NPCs) classify images by averaging conditional class probabilities over the attributes predicted by a neural network.
Direct enumeration takes time exponential in the number of attribute groups.
Our approximation averages the circuit's joint scores instead and normalizes them across classes.
We show that this generative inference rule is a factorized soft-evidence query that smooth and decomposable circuits can evaluate in linear time, both during training and at test time.
On the \npcMatchedSmallKN{} benchmarks where enumeration is feasible, our accuracy differs from that of enumeration by at most \npcMatchedSmallKMaxAbs{} percentage points when each model trains with its own inference rule.
On CUB-200 and SUN, where enumeration is infeasible, generative inference takes less circuit time than sampled discriminative inference.
\end{abstract}

\section{Introduction}

Deep neural networks can achieve high classification accuracy, but their predictions can be difficult to interpret. Neuro-symbolic models combine neural perception with an explicit symbolic representation~\citep{manhaeve2018deepproblog}. Concept bottleneck models (CBMs)~\citep{koh2020cbm} predict a predefined set of named attributes from an image and use a class head to predict the label. Practitioners can inspect and correct the predicted attributes at test time. Later concept-based classifiers extend this design~\citep{espinosa2022cem,chen2025npc}.

A standard CBM class head maps attribute inputs to class scores. A linear head combines its inputs additively, while a nonlinear head can model interactions between them. The head alone does not model a distribution over attributes. Missing inputs can be handled with a separate procedure, such as imputation. NPCs~\citep{chen2025npc} replace this head with a probabilistic circuit~\citep{choi2020pc} that models a joint distribution over the attributes and class. The circuit can sum over missing attribute values when predicting the class and infer missing attributes by conditioning on the observed ones. NPC circuits can also encode prior logical rules relating attributes and classes, as demonstrated by \citet[Section~3.2.2]{chen2025npc}.

NPCs predict the class by averaging the circuit's class conditional probabilities over the recognizer's attribute distribution.
The original implementation enumerates all attribute assignments, whose number grows exponentially with the number of attribute groups~\citep{chen2025npc}.
RNPC~\citep{chen2025rnpc} reduces the practical cost by considering high-probability configurations, but its worst-case cost remains exponential.
Previous NPC studies report image-classification results with at most \npcPubLitMaxGroupsImage{} attribute groups.
CUB-200 and SUN have \npcKCub{} and \npcKSun{} binary attributes, respectively, making enumeration infeasible.

We propose generative inference using the same NPC architecture.
For each class, it averages the circuit's joint scores over the recognizer's attribute distribution, then normalizes these averages across classes.
The resulting predictor approximates the original NPC predictor, which we call discriminative inference.

The factorized attribute predictions make the new scores soft-evidence queries.
A smooth and decomposable circuit incorporates the evidence into its leaf functions and evaluates the required sums without enumerating attribute assignments.
All class probabilities can therefore be computed in time linear in circuit size (Theorem~\ref{thm:gen_tractable}).
The scores are differentiable, so training both modules can use the same tractable computation.

We make four contributions. (1) We formulate generative NPC inference as a factorized soft-evidence query. This approximates the original predictor and can be evaluated exactly in time linear in circuit size (Theorem~\ref{thm:gen_tractable}). (2) Under attribute sufficiency, we bound each prediction's total-variation distance from the true class posterior using errors in the attribute distribution and the circuit's class conditional (Section~\ref{sec:tv}). (3) We use the same differentiable computation for training, model selection, and inference. This avoids a mismatch between the inference used during training and testing and improves the accuracy of generative inference in our experiments (Appendix~\ref{app:objective}, Table~\ref{tab:objective}). (4) We evaluate on \npcNDatasets{} benchmarks with \npcKMin{} to \npcKMax{} attribute groups, training and testing each model with its corresponding inference rule. Our accuracy differs from enumerated inference by at most \npcMatchedSmallKMaxAbs{} percentage points where enumeration is feasible. On CUB-200 and SUN, we compare accuracy and circuit inference time with sampled discriminative inference and control the class-loss scale in both objectives (Section~\ref{sec:experiments}, Appendix~\ref{app:scale_control}).

\section{Related Work}
\label{sec:related}

\paragraph{Concept-based interpretable models.} Concept bottleneck models predict a class through an intermediate concept layer~\citep{koh2020cbm}. Extensions change how the concept set is constructed~\citep{oikarinen2023lfcbm}, how concept uncertainty is propagated~\citep{kim2023probcbm}, and how dependencies between concepts are modeled~\citep{vandenhirtz2024scbm}. Concept embedding models pass a per-concept embedding to the classifier~\citep{espinosa2022cem}. Energy-based concept bottleneck models score input, concept, and class tuples with trained energy networks~\citep{xu2024ecbm}. \citet{poeta2025cxai} survey concept-based models. NPCs replace the class head with a probabilistic circuit and predict by summing over attribute assignments~\citep{chen2025npc}. RNPC~\citep{chen2025rnpc} and CNPC~\citep{chen2026cnpc} retain the exponential worst-case cost of this sum. Our generative inference addresses this cost.

\paragraph{Probabilistic circuits and tractable inference.} Probabilistic circuits~\citep{choi2020pc}, including sum-product networks~\citep{poon2011spn}, answer marginal queries in linear circuit time when they are smooth and decomposable. Prior work trains sum-product networks with generative~\citep{poon2011spn} or discriminative objectives~\citep{gens2012dspn}. We distinguish generative and discriminative inference for NPCs. The circuit operations used by generative inference satisfy the tractability conditions of \citet{vergari2021atlas}. In general, those conditions do not give the same guarantee for the conditional ratio inside discriminative inference (Remark~\ref{rem:disc_hard}).

NPC and RNPC analyses bound prediction error using errors from the recognizer and circuit~\citep{chen2025npc,chen2025rnpc}. \citet{kang2024colep} combine component robustness guarantees. Our Theorem~\ref{thm:tv_main} bounds total-variation error for each input under attribute sufficiency, with its circuit term averaged over the model's reweighted attribute distribution. Appendix~\ref{app:bound_eval} evaluates these terms using annotations and labels.

\section{Preliminaries}
\label{sec:preliminaries}

\subsection{Notation and Assumptions}
\label{sec:notation}

Let $X$ be the input, $Y \in \mathcal{Y}$ the class label, and $C := |\mathcal{Y}|$ the number of classes. The attribute vector $A = (A_1,\ldots,A_K)$ contains $K$ groups. Group $k$ takes one of $m_k := |\mathcal{A}_k|$ categorical values; $m_k=2$ for a binary attribute. A complete assignment $a=(a_1,\ldots,a_K)$ specifies one value for each group, so there are $\prod_k m_k$ assignments. An annotation may permit several values in a group, defining a set of allowed assignments.

The neural recognizer $f_\theta$, with parameters $\theta$, predicts a categorical distribution $\boldsymbol{\pi}^{(k)}(x)$ for each group. We write $\pi_k(a_k\mid x)$ for its probability of value $a_k$. Both inference methods use the product $\pi(a\mid x):=\prod_k \pi_k(a_k\mid x)$, abbreviated $\pi(a)$ for a fixed input.

The circuit $g_\omega$, with parameters $\omega$, assigns a nonnegative joint score $\tilde{P}_\omega(a,y)$, which need not be normalized (Remark~\ref{rem:unnormalized}). Define $\tilde{P}_\omega(a):=\sum_y\tilde{P}_\omega(a,y)$ and $P_\omega(y\mid a):=\tilde{P}_\omega(a,y)/\tilde{P}_\omega(a)$ wherever $\tilde{P}_\omega(a)>0$. In our models, softmax parameterization gives strictly positive leaf probabilities and sum weights, so this conditional is defined for every assignment. Let $P_D$ denote the true data distribution and $\lVert P-Q\rVert_{\mathrm{TV}}:=\tfrac12\lVert P-Q\rVert_1$.

\begin{assumption}[Attribute sufficiency]
\label{ass:sufficiency}
$Y \independent X \mid A$, so $P_D(y \mid x) = \sum_a P_D(y \mid a)\, P_D(a \mid x)$.
\end{assumption}

\begin{assumption}[Factorized recognizer predictions]
\label{ass:cond_indep}
The recognizer represents its joint attribute prediction as $\pi(a\mid x)=\prod_{k=1}^K\pi_k(a_k\mid x)$.
\end{assumption}

Assumption~\ref{ass:sufficiency}, also used by \citet{chen2025npc}, states that the attributes contain all input information needed to predict the class. Theorem~\ref{thm:tv_main} uses this assumption. Assumption~\ref{ass:cond_indep} specifies how the recognizer represents attribute uncertainty; it does not require the true posterior $P_D(A\mid X)$ to factorize. Theorem~\ref{thm:gen_tractable} evaluates the resulting soft-evidence query exactly even when the recognizer's distribution differs from the true attribute posterior.

\subsection{Probabilistic Circuits}
\label{sec:pc_prelims}

A probabilistic circuit (PC) $\mathcal S$ is a directed acyclic graph of leaf, product, and sum nodes~\citep{choi2020pc}. Leaves represent nonnegative functions of individual variables. Product nodes multiply their children's outputs; sum nodes combine them with nonnegative weights $\eta$. A node's scope $\mathrm{sc}(v)$ is the set of variables in the subgraph rooted at $v$, and $\mathrm{ch}(v)$ denotes its children. For an assignment $\mathbf z$, its output is
\begin{equation}
P_v(\mathbf{z}) =
\begin{cases}
f_v(z_{\mathrm{sc}(v)}) & v \text{ is a leaf},\\
\prod_{c \in \mathrm{ch}(v)} P_c(\mathbf{z}) & v \text{ is a product node},\\
\sum_{c \in \mathrm{ch}(v)} \eta_{v,c} P_c(\mathbf{z}) & v \text{ is a sum node}.
\end{cases}
\label{eq:pc_forward}
\end{equation}
Evaluating nodes from leaves to root computes $\tilde P_\omega$ in $O(|\mathcal S|)$ time. Here $|\mathcal S|$ counts sum and product edges and leaf parameters. A circuit is \emph{decomposable} when every product node has children with disjoint scopes, and \emph{smooth} when every sum node has children with the same scope. These properties also allow exact marginalization in one pass: replace a leaf over a marginalized variable by $\sum_z f_v(z)$, and evaluate the remaining nodes as usual~\citep{choi2020pc}.

\subsection{Neural Probabilistic Circuits}
\label{sec:npc_prelims}

An NPC pairs a neural attribute recognizer with a probabilistic circuit over attributes and the class~\citep{chen2025npc}. Let $T(y)_a:=P_\omega(Y=y\mid A=a)$. The original predictor averages these class conditionals under the recognizer's distribution:
\begin{equation}
\begin{aligned}
h^{\textnormal{disc}}(y \mid x)
&= \sum_a T(y)_a \prod_{k=1}^K \pi_k(a_k \mid x) \\
&= \Bigl\langle T(y), \bigotimes_{k=1}^K \boldsymbol{\pi}^{(k)}(x) \Bigr\rangle.
\end{aligned}
\label{eq:npc_sum}
\end{equation}
We call Eq.~\eqref{eq:npc_sum} discriminative inference. Enumeration computes $T(y)_a$ for all $C\prod_k m_k$ combinations of attributes and classes. In our circuits, one forward pass returns all class scores for an assignment, so constructing this table costs $O(|\mathcal{S}|\prod_k m_k)$. A fixed model can reuse the table across inputs, but evaluating Eq.~\eqref{eq:npc_sum} still requires summing over every attribute assignment. The storage and per-input work therefore grow exponentially with $K$. Section~\ref{sec:method} introduces generative inference, an approximation that costs $O(|\mathcal{S}|)$.

\section{Generative Inference in Neural Probabilistic Circuits}
\label{sec:method}

We define the generative class scores, show how to compute them as soft-evidence queries, and use the same computation for training. Appendix~\ref{app:algorithm} gives the inference algorithm.

\subsection{The Generative Class Score}
\label{sec:gen_predictor}

For a trained NPC, define the class score
\begin{equation}
\begin{aligned}
s_y(x) &:= \E_{\boldsymbol{\pi}(x)}\!\left[\tilde{P}_\omega(A, Y{=}y)\right] \\
&= \sum_a \tilde{P}_\omega(a, y) \prod_{k=1}^K \pi_k(a_k \mid x),
\end{aligned}
\label{eq:class_score}
\end{equation}
which averages the circuit's joint score for class $y$ under the recognizer's attribute distribution. Generative inference normalizes these scores across classes:
\begin{equation}
h^{\textnormal{gen}}(y \mid x) \;:=\; \frac{s_y(x)}{\sum_{y'} s_{y'}(x)},
\qquad
\hat{y} \;=\; \arg\max_y s_y(x).
\label{eq:gen_predictor_ratio}
\end{equation}
Our implementation computes the log scores and applies a softmax to obtain these class probabilities. Theorem~\ref{thm:gen_tractable} gives their circuit cost.

\begin{remark}[Unnormalized circuit]
\label{rem:unnormalized}
Multiplying all circuit scores by a positive constant leaves $h^{\textnormal{gen}}$, $P_\omega(Y\mid a)$, and the reweighted posterior of Eq.~\eqref{eq:qomega} unchanged. Inference therefore does not require a normalized circuit. The class-score normalizer must be positive. The strictly positive parameterization used here also defines $P_\omega(Y\mid a)$ for every assignment, as required by Theorem~\ref{thm:tv_main}.
\end{remark}

\subsection{The Class Score as a Factorized Soft-Evidence Query}
\label{sec:soft_evidence}
\label{sec:tractable}

A factorized soft-evidence query assigns a nonnegative weight $w_k(b)$ to each value $b$ of each attribute group. The weights need not sum to one. For class $y$, the query is
\begin{equation}
\mathcal{Q}_y(w) \;:=\; \sum_a \tilde{P}_\omega(a,y)\prod_{k=1}^K w_k(a_k).
\label{eq:soft_evidence}
\end{equation}
Our class score uses $w_k=\pi_k(\cdot\mid x)$. A smooth and decomposable circuit evaluates this weighted sum by combining the evidence with its leaf functions. It does not enumerate complete attribute assignments.

\begin{theorem}[Time complexity of generative inference]
\label{thm:gen_tractable}
Let $\mathcal S$ be smooth and decomposable over $(A,Y)$, with nonnegative scores $\tilde P_\omega$. At each attribute leaf $v$ over $A_k$, use $\sum_b w_k(b)P_v(b)$; at each class leaf, use $\sum_y\lambda_yP_v(y)$. The forward pass computes $F(w,\lambda)=\sum_y\lambda_y\mathcal Q_y(w)$ in $O(|\mathcal S|)$ time. Set $w_k=\pi_k(\cdot\mid x)$ and $\lambda=\mathbf1$, and assume $Z_\omega(x):=F(w,\mathbf1)>0$. One backward pass computes all class probabilities and attribute marginals in $O(|\mathcal S|)$ time:
\begin{equation}
\begin{aligned}
h^{\textnormal{gen}}(y\mid x)&=\frac{1}{Z_\omega(x)}\frac{\partial F}{\partial\lambda_y},\\
q_\omega(A_k=b\mid x)&=\frac{\pi_k(b\mid x)}{Z_\omega(x)}\frac{\partial F}{\partial w_k(b)}.
\end{aligned}
\label{eq:backward}
\end{equation}
The derivatives are evaluated at these evidence weights.
\end{theorem}
Here $q_\omega$ is the circuit's attribute posterior after incorporating the recognizer's soft evidence (Eq.~\eqref{eq:qomega}). Equation~\eqref{eq:backward} also allows zero evidence weights. The network polynomial and its derivatives are established circuit computations~\citep{darwiche2003differential}. The forward pass also follows from Theorem~1 of \citet{liu2024inpainting} and the composition rules of \citet{vergari2021atlas}. Our contribution is identifying the generative approximation to NPC inference as such a query, enabling both inference and training without enumeration. Appendix~\ref{app:soft_evidence_proof} gives the proof. In the circuits used in our experiments, the class enters at the root layer, so one forward pass already returns all class scores.

\subsection{Comparison with Discriminative Inference}
\label{sec:disc_compare}

Under attribute sufficiency, discriminative inference equals the true class posterior when both $\pi(A\mid x)$ and $P_\omega(Y\mid A)$ match the corresponding data distributions. Generative inference uses different weights and need not give the same predictor. The two coincide when $\tilde P_\omega(a)$ is constant on the support of $\pi(\cdot\mid x)$. Section~\ref{sec:tv} bounds the error of the generative predictor.

\begin{remark}[Why discriminative inference can be expensive]
\label{rem:disc_hard}
Discriminative inference divides $\tilde P_\omega(a,y)$ by $\sum_{y'}\tilde P_\omega(a,y')$ separately for each assignment before averaging. This quotient is not the function encoded by the circuit, and smoothness and decomposability alone do not provide a linear-time evaluation of its expectation. A special case is a factorized attribute score, $\tilde P_\omega(a)=\prod_k\psi_k(a_k)>0$. Then the weights $\pi_k(a_k\mid x)/\psi_k(a_k)$ reduce discriminative inference to the query in Eq.~\eqref{eq:soft_evidence}. Our generative inference does not require this additional factorization of the circuit.
\end{remark}

We evaluate discriminative inference by enumeration where feasible and by sampling otherwise (Section~\ref{sec:experiments}).

\subsection{Learning NPCs through Generative Inference}
\label{sec:objective}

We follow the three-stage training procedure of \citet{chen2025npc}. Stage~1 trains the attribute recognizer. Stage~2 fits the circuit to attribute vectors sampled from that recognizer and their class labels, first with a generative objective and then with class cross-entropy. Stage~3 fine-tunes both modules using a class loss and the retained attribute loss.

For generative inference, the class loss is cross-entropy on $\mathrm{softmax}(\rho\log s(x))$, where $\rho=1$ on the four small-$K$ benchmarks. On CUB-200 and SUN, $\rho=e^t$ is learned with the model. For fixed scores, this positive scale changes confidence but not the predicted class. At unit scale, the class loss is $-\log h^{\textnormal{gen}}(y\mid x)$. The full loss adds $\lambda_c\mathcal L_{\mathrm{attr}}$, where $\mathcal L_{\mathrm{attr}}$ is the mean cross-entropy over attribute groups and $\lambda_c=1$ in the reported models (Appendix~\ref{app:stage3}). We select the checkpoint by validation accuracy using generative inference. Training, model selection, and testing therefore use the same class decision rule.

\paragraph{Discriminative training objectives.} The enumerated class loss is $\mathcal L^{\textnormal{enum}}=-\log\sum_a\pi(a\mid x)P_\omega(y\mid a)$. Its conditional table must be recomputed after each parameter update, making training infeasible when there are too many assignments. The sampled baseline instead draws $n$ assignments from $\bar\pi=\operatorname{stopgrad}\pi$ and uses importance weights $\varrho_s=\pi(a^{(s)}\mid x)/\bar\pi(a^{(s)}\mid x)$:
\begin{equation}
\begin{aligned}
\widehat{\mu}(y) &= \frac{1}{n}\sum_{s=1}^{n} \varrho_s\, P_\omega\bigl(y \mid a^{(s)}\bigr),\\
\mathcal{L}^{\textnormal{samp}} &= -\log \frac{\widehat{\mu}(y)^\rho}{\sum_{y'} \widehat{\mu}(y')^\rho}.
\end{aligned}
\label{eq:obj_samp}
\end{equation}
The sampling distribution is held fixed during differentiation. Each weight equals one in value but retains a gradient through $\pi$. We average class probabilities before taking logarithms and scaling the log scores by $\rho$, using the same scale policy as Gen. Averaging the negative log probabilities instead would optimize a different objective. The finite-sample loss is biased because of the logarithm (Appendix~\ref{app:objective}). Both objectives retain the attribute loss and update both modules. Validation accuracy under the corresponding inference rule determines which checkpoint we use.

The released trainer of \citet{chen2025npc} freezes the circuit during Stage~3. Our comparisons update both modules for all three objectives from the same initialization. Appendix~\ref{app:exp_details} describes these implementation differences, and Section~\ref{sec:ablation_objective} compares the resulting models.

\section{Performance Guarantee of Generative Inference}
\label{sec:tv}

To compare generative inference with the true class posterior, define the reweighted attribute distribution
\begin{equation}
\begin{aligned}
q_\omega(a\mid x) &:= \frac{\tilde{P}_\omega(a)\,\pi(a\mid x)}{Z_\omega(x)},\\
Z_\omega(x) &:= \sum_{a'} \tilde{P}_\omega(a')\,\pi(a'\mid x).
\end{aligned}
\label{eq:qomega}
\end{equation}
The circuit's attribute scores reweight the recognizer's predictions. The normalizer is the soft-evidence query computed in Theorem~\ref{thm:gen_tractable}. Although $\pi$ factorizes, $q_\omega$ can represent dependencies through $\tilde P_\omega(A)$. Substituting $\tilde P_\omega(a,y)=P_\omega(y\mid a)\tilde P_\omega(a)$ into Eq.~\eqref{eq:gen_predictor_ratio} gives
\begin{equation}
h^{\textnormal{gen}}(y\mid x) \;=\; \sum_a P_\omega(y\mid a)\, q_\omega(a\mid x).
\label{eq:gen_predictor}
\end{equation}

\paragraph{Component error terms.} This mixture separates error in the attribute distribution from error in the circuit's class conditional:
\begin{align}
\mathrm{TV}_C(a)
&:= \bigl\lVert P_\omega(Y\mid a) - P_D(Y\mid a) \bigr\rVert_{\mathrm{TV}},
\label{eq:TV_C}
\\
\mathcal{E}_C^{\mathrm{TV}}(x)
&:= \E_{a\sim q_\omega(\cdot\mid x)}\mathrm{TV}_C(a),
\label{eq:TV_C_E}
\\
\mathrm{TV}_F(x)
&:= \bigl\lVert q_\omega(A\mid x) - P_D(A\mid x) \bigr\rVert_{\mathrm{TV}}.
\label{eq:TV_F}
\end{align}
$\mathrm{TV}_C(a)$ measures the circuit's conditional error at assignment $a$, and $\mathcal E_C^{\mathrm{TV}}(x)$ averages it under $q_\omega$. The attribute term $\mathrm{TV}_F(x)$ compares the reweighted distribution with the true attribute posterior. If $P_D(a)=0$, the data conditional is undefined. We set $P_D(Y\mid a)=P_\omega(Y\mid a)$ there, so $\mathrm{TV}_C(a)=0$; probability assigned outside the data support is still accounted for by $\mathrm{TV}_F$ (Appendix~\ref{app:tv_main_proof}).

\begin{theorem}[Compositional TV bound]
\label{thm:tv_main}
Assume Assumption~\ref{ass:sufficiency} and $\tilde{P}_\omega > 0$, which makes
$P_\omega(Y \mid a)$ and $q_\omega$ well defined. Then for every input $x$,
\begin{equation}
\bigl\lVert h^{\textnormal{gen}}(\cdot\mid x) - P_D(\cdot\mid x) \bigr\rVert_{\mathrm{TV}}
\;\le\; \mathrm{TV}_F(x) + \mathcal{E}_C^{\mathrm{TV}}(x),
\label{eq:tv_pointwise}
\end{equation}
and $\E_X\lVert h^{\textnormal{gen}}(\cdot\mid X) - P_D(\cdot\mid X)\rVert_{\mathrm{TV}} \le \E_X\mathrm{TV}_F(X) + \E_X\mathcal{E}_C^{\mathrm{TV}}(X)$.
\end{theorem}

\begin{proof}[Proof sketch]
Add and subtract $\sum_a P_D(y\mid a)q_\omega(a\mid x)$ in the difference between the two class distributions. The triangle inequality separates the circuit's conditional error from the attribute-distribution error. Summing over classes and dividing by two gives the bound. Appendix~\ref{app:tv_main_proof} gives the full proof.
\end{proof}

\paragraph{Use of the bound.} Small attribute and circuit terms ensure that the generative approximation is close to the true class posterior. On validation data with attribute annotations and class labels, estimates can help identify whether to investigate attribute inference or the circuit's class conditional. The attribute term includes the circuit's reweighting, so it does not isolate recognizer error. Appendix~\ref{app:bound_eval} explains how annotation coverage limits this diagnostic use.

The bound also gives a condition for successful correction. If the true attribute posterior is concentrated on a single vector, replacing the recognizer output with that vector makes $\mathrm{TV}_F=0$. If those attributes determine the class and $\mathrm{TV}_C<1/2$, the corrected prediction is guaranteed to be correct. Appendix~\ref{app:bound_eval} evaluates the bound and this condition using an annotation-based reference. On MNIST-Add and GTSRB, the reference agrees with the observed labels and the bound matches the measured TV distance to the reported precision ($\npcBdRhsMnist$ and $\npcBdRhsGtsrb$). Evaluating the bound from a test image alone still requires estimating unknown data distributions; reliable error detection remains future work.

\section{Experiments}
\label{sec:experiments}

We compare NPC inference methods by test accuracy and circuit inference time on datasets with small and large attribute spaces.

% Generated by analysis/paper1/reconcile_numbers.py. Do not edit by hand; regenerate with
% scripts/p1_rebuild_paper.sh, which reads the run artifacts.
\begin{table*}[t]
\centering
\small
\setlength{\tabcolsep}{4pt}
\caption{Top-1 test accuracy (\%), mean $\pm$ standard deviation over 3 training seeds.
Each NPC uses its training inference rule at test time. All NPC methods use the same class-loss scale policy within each dataset.
Bold marks the highest NPC accuracy when its lead over the next highest satisfies Appendix~\ref{app:paired}'s rule.
A dash denotes infeasible enumeration; $n$ is the test-time sample count.}
\label{tab:accuracy}
\resizebox{\linewidth}{!}{%
\begin{tabular}{lccc cc ccc c}
\toprule
& & & & \multicolumn{2}{c}{Baselines} & \multicolumn{3}{c}{NPC, training/inference matched} & \\
\cmidrule(lr){5-6} \cmidrule(lr){7-9}
Dataset & $K$ & $C$ & $\prod_k m_k$ & DNN & CBM & Gen & Disc-Enum & Disc-MC & $n$ \\
\midrule
MNIST-Add & 2 & 19 & $10^{2}$ & 98.95 $\pm$ 0.14 & 98.91 $\pm$ 0.12 & 98.98 $\pm$ 0.12 & 98.91 $\pm$ 0.05 & 98.84 $\pm$ 0.22 & 100 \\
GTSRB & 4 & 43 & $3{,}120$ & 99.86 $\pm$ 0.08 & 99.92 $\pm$ 0.05 & 99.93 $\pm$ 0.04 & 99.93 $\pm$ 0.05 & 99.92 $\pm$ 0.01 & 100 \\
AwA2 & 4 & 50 & $3{,}402$ & 93.22 $\pm$ 0.12 & 91.91 $\pm$ 0.64 & 87.15 $\pm$ 1.76 & 89.44 $\pm$ 0.22 & 89.40 $\pm$ 0.19 & 100 \\
CelebA & 5 & 127 & $108$ & 36.78 $\pm$ 0.06 & 36.80 $\pm$ 0.07 & 34.57 $\pm$ 0.10 & 34.93 $\pm$ 0.19 & 34.85 $\pm$ 0.06 & 107 \\
CUB-200 & 112 & 200 & $2^{112}$ & 81.62 $\pm$ 0.71 & 81.73 $\pm$ 0.11 & 78.16 $\pm$ 1.00 & --- & 77.24 $\pm$ 1.15 & 113 \\
SUN & 102 & 717 & $2^{102}$ & 51.49 $\pm$ 0.95 & 47.31 $\pm$ 0.91 & \textbf{30.98 $\pm$ 1.17} & --- & 27.79 $\pm$ 1.89 & 129 \\
\bottomrule
\end{tabular}}
\end{table*}

\subsection{Experimental Setup}
\label{sec:setup}

\paragraph{Datasets.} We evaluate on \npcNDatasets{} image benchmarks: MNIST-Add~\citep{lecun1998mnist}, GTSRB~\citep{stallkamp2011gtsrb}, AwA2~\citep{xian2018awa2}, CelebA~\citep{liu2015celeba}, CUB-200~\citep{wah2011cub}, and SUN~\citep{sun}.
MNIST-Add pairs two digit images and labels each pair by their sum, following \citet{manhaeve2018deepproblog}.
Table~\ref{tab:accuracy} gives the numbers of attribute groups and classes.
CUB-200 and SUN have $\npcProdCub$ and $\npcProdSun$ possible attribute assignments, respectively, making enumeration infeasible.
Appendix~\ref{app:exp_details} describes the data splits, attributes, and training settings.

\paragraph{Methods and baselines.}

We compare three NPC inference methods:
\begin{itemize}
    \item \textbf{Disc-Enum}: discriminative inference~\citep{chen2025npc}, Eq.~\eqref{eq:npc_sum}, evaluated by enumerating all $\prod_km_k$ assignments.
    \item \textbf{Disc-MC-$n$}: the same predictor estimated from $n$ sampled attribute assignments.
    \item \textbf{Gen}: our generative predictor, evaluated exactly by a soft-evidence query.
\end{itemize}
For Table~\ref{tab:accuracy}, we train and test each method with its corresponding inference rule.
Gen and Disc-MC start from the same pretrained models on CUB-200 and SUN. Each learns a positive scale for the class log scores, which affects the gradients from class supervision relative to attribute supervision. All NPC methods use unit scale on the other \npcMatchedSmallKN{} benchmarks (Appendix~\ref{app:scale_control}).
Table~\ref{tab:objective} also evaluates all feasible inference methods on each checkpoint, allowing training and inference effects to be compared separately.
We adopt the DNN and joint-CBM baseline designs used by \citet{chen2025npc}.
The DNN has a linear class head; the joint CBM~\citep{koh2020cbm} has a linear class head on attribute logits.
They use the same backbone architectures and data splits as NPC.
Appendix~\ref{app:baselines} describes their configurations and the difference in CUB-200 attribute annotations.

\paragraph{Metrics.} Accuracy is top-1 test accuracy.
Circuit inference time is the wall-clock time to score the full test split from cached recognizer outputs.
It excludes image loading and recognizer evaluation, which are shared on a fixed checkpoint.
We average over \npcNSeeds{} training seeds; for sampled inference, we first average over \npcNMcSeeds{} Monte Carlo seeds within each trained model.
Appendix~\ref{app:paired} defines the paired comparison used to assess differences across training seeds.

\paragraph{Implementation.} NPC uses a ResNet~\citep{he2016resnet} recognizer, with ResNet-34 on the four small-$K$ benchmarks and ResNet-50 on CUB-200 and SUN.
The circuit is an EiNet~\citep{peharz2020einsum} with a RAT-SPN region graph~\citep{peharz2020ratspn}.
Its class variable enters at the root layer, so one forward pass returns all class scores.
The three training stages follow \citet{chen2025npc}, with the differences described in Appendix~\ref{app:exp_details}.
CUB-200 follows the preprocessing of \citet{koh2020cbm}; SUN uses the whole image because its attributes describe the scene.

\subsection{Accuracy and Inference Time}
\label{sec:main_results}

\begin{figure*}[t]
\centering
\begin{minipage}[t]{0.48\linewidth}
\centering
\includegraphics[width=\linewidth]{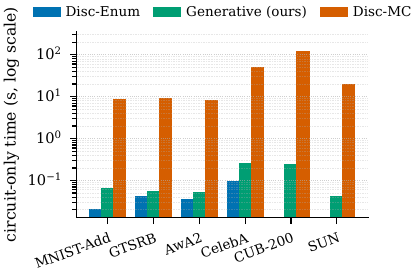}
\caption{Circuit inference time for the full test split, on a logarithmic scale.
Means over \npcNSeeds{} training seeds; Table~\ref{tab:timing} gives values and standard deviations.
Disc-Enum is infeasible on CUB-200 and SUN.
These measurements exclude image loading and recognizer evaluation.}
\label{fig:speed_scaling}
\end{minipage}\hfill
\begin{minipage}[t]{0.48\linewidth}
\centering
\includegraphics[width=\linewidth]{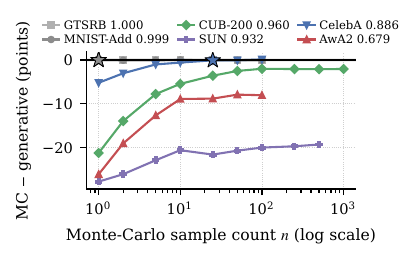}
\caption{Sampled discriminative accuracy minus generative accuracy as the sample count increases.
Each curve uses the same generative-trained checkpoint (seed \npcAblSeed{}).
Stars mark the smallest tested count with accuracy at most \npcAblParityTol{} percentage points below Gen; the shaded band spans $\pm\npcAblParityTol$ points.
Legend values give the mean largest attribute probability, $\bar\pi_{\max}$ (Appendix~\ref{app:mc_sweep}).}
\label{fig:mc_ablation}
\end{minipage}
\end{figure*}

\paragraph{Speed.} Generative inference takes $\npcGenTimeMin$ to $\npcGenTimeMax$ seconds of circuit time per test split (Figure~\ref{fig:speed_scaling}).
On the \npcEnumFeasibleNds{} small-$K$ benchmarks, enumeration builds a conditional table once and reuses it for every input.
In this run, enumeration takes $\npcEnumOverGenMin$ to $\npcEnumOverGenMax$ times the generative circuit time (Table~\ref{tab:timing}).
This table becomes infeasible on CUB-200 and SUN, where sampled discriminative inference takes $\npcSpeedupCub\times$ and $\npcSpeedupSun\times$ the generative circuit time, respectively.
The linear cost follows from Theorem~\ref{thm:gen_tractable}; these cross-dataset timings are not a controlled experiment in attribute count.

Sampling time depends on the draw count.
Table~\ref{tab:accuracy} uses counts sufficient, by Hoeffding's inequality and a union bound, to estimate all class probabilities at one input within $\npcHoeffEps$ with probability at least $1-\npcHoeffDelta$ (Appendix~\ref{app:mc_budget}).
This is a conservative probability-error bound, not a requirement for classification accuracy.
Figure~\ref{fig:mc_ablation} tests smaller counts.
MNIST-Add and GTSRB match generative accuracy within \npcAblParityTol{} points at one draw; CelebA does so at \npcAblSstarCeleba{} draws.
AwA2, CUB-200, and SUN do not reach that tolerance at the tested budgets.
As the figure uses generative-trained checkpoints, a remaining gap can also reflect the difference between the two predictors.

\paragraph{Accuracy.} With training and inference matched, generative and enumerated NPC accuracy differ by at most \npcMatchedSmallKMaxAbs{} percentage points on the four small-$K$ benchmarks.
% Generated from the complete matched-scale controls.
The mean paired accuracy differences (Gen minus Disc-MC) are $\npcScaleCubLearnedGap$ percentage points on CUB-200 and $\npcScaleSunLearnedGap$ on SUN.
The CUB-200 difference changes sign across seeds, and Gen is more accurate on SUN for all three seeds.

In Table~\ref{tab:accuracy}, the DNN and joint CBM are more accurate than the reported NPC models on AwA2, CelebA, CUB-200, and SUN.
NPC also supports queries through its joint attribute model.
Appendix~\ref{app:benefits} evaluates missing attributes, annotation-based corrections, and attribute inference without an image, including comparisons with three CBM variants.

\subsection{The Choice of Stage-3 Objective}
\label{sec:ablation_objective}

We compare the generative, enumerated discriminative, and sampled discriminative objectives using the same pretrained recognizer and circuit for each dataset and seed.
The sampled objective uses \npcObjVerifyCondSamples{} draws per training input.
Each training run updates both modules and selects its checkpoint by validation accuracy under its corresponding inference.
Table~\ref{tab:objective} then evaluates every feasible inference on each checkpoint.

Changing only the inference rule can reduce accuracy in either direction.
For example, the AwA2 enumeration-trained model achieves \npcObjMatchedEnumAwa\% with enumeration and \npcObjEnumAwa\% with generative inference; our model achieves \npcObjExactAwa\% with generative inference and \npcEnumAwa\% with enumeration.
This is expected because our predictor approximates the original NPC inference.
Training with the intended inference rule avoids this mismatch.
Appendix~\ref{app:objective} describes the checkpoints used for this analysis.
Appendix~\ref{app:calib_stage3} also tests short fine-tuning to adapt an existing checkpoint.

\section{Conclusion}
\label{sec:conclusion}

We identify a generative approximation to NPC inference that is a factorized soft-evidence query.
Established circuit operations evaluate it in time linear in circuit size and support joint training of the recognizer and circuit.
One forward and one backward pass give all class probabilities and attribute marginals.
The method allows NPCs to use \npcKMax{} attribute groups without enumeration and reduces circuit inference time on CUB-200 and SUN.
Future work includes training circuits to better support annotation-based queries, developing reliable error scores from the bound, and using attribute posteriors to choose which attributes to request from a user.

\label{p:maintextend}

\section*{AI Disclosure Statement}
We used generative AI tools to help implement and debug experiments, analyze results, refine mathematical arguments and draft parts of the manuscript. Checks included comparing circuit predictions with explicit sums on small problems and recomputing the reported comparisons from saved results.

\section*{Impact Statement}
We use existing vision benchmarks and collect no new human-subjects data.
CelebA contains identifiable facial images and subjective attributes, including judgments about physical appearance.
Its splits are made over images rather than identities.
We use the attribute-based task defined in prior NPC work (Appendix~\ref{app:exp_details}).
Because joint training can change the recognizer's attribute predictions, their agreement with annotations should be evaluated alongside class accuracy when using them as explanations.

\bibliographystyle{plainnat}
\bibliography{references}

\clearpage
\appendix
\label{p:appendixstart}
\section*{Reproducibility}

The main comparisons use \npcNSeeds{} training seeds.
Sampled inference results in Tables~\ref{tab:accuracy} and~\ref{tab:objective} average \npcNMcSeeds{} Monte Carlo seeds per trained model.
Appendix~\ref{app:exp_details} gives the data splits, architectures, preprocessing, and training settings.
Appendix~\ref{app:paired} defines the paired comparisons, and Algorithm~\ref{alg:gen_readout} describes inference.
The additional experiments state their protocols in Appendices~\ref{app:bound_eval} to~\ref{app:scale_control}.

\section{Proof of Theorem~\ref{thm:tv_main}}
\label{app:tv_main_proof}

\begin{proof}
Fix an input $x$. Assumption~\ref{ass:sufficiency} gives $P_D(y\mid x)=\sum_a P_D(y\mid a)P_D(a\mid x)$, and Eq.~\eqref{eq:gen_predictor} gives $h^{\textnormal{gen}}(y\mid x)=\sum_a P_\omega(y\mid a)q_\omega(a\mid x)$. For assignments with $P_D(a)=0$, set $P_D(Y\mid a)=P_\omega(Y\mid a)$ as in Section~\ref{sec:tv}. All conditionals then sum to one. Adding and subtracting $\sum_a P_D(y\mid a)q_\omega(a\mid x)$ yields
\begin{align}
h^{\textnormal{gen}}(y\mid x) - P_D(y\mid x)
&\;=\; \sum_a \bigl[P_\omega(y\mid a) - P_D(y\mid a)\bigr]\, q_\omega(a\mid x) \nonumber\\
&\quad + \sum_a P_D(y\mid a)\, \bigl[q_\omega(a\mid x) - P_D(a\mid x)\bigr].
\label{eq:app_tv_split}
\end{align}
Denote the two summands on the right by $U_C(y)$ and $U_F(y)$. Summing $|\cdot|$ over $y$ and using the triangle inequality inside each summand,
\begin{align}
\sum_y |U_C(y)| \;&\le\; \sum_a q_\omega(a\mid x)\, \sum_y \bigl|P_\omega(y\mid a) - P_D(y\mid a)\bigr| \notag \\
\;&=\; 2 \sum_a q_\omega(a\mid x)\, \mathrm{TV}_C(a) \;=\; 2\,\mathcal{E}_C^{\mathrm{TV}}(x), \label{eq:app_tv_circuit}\\
\sum_y |U_F(y)| \;&\le\; \sum_a \bigl|q_\omega(a\mid x) - P_D(a\mid x)\bigr|\, \underbrace{\sum_y P_D(y\mid a)}_{=\,1} \;=\; 2\,\mathrm{TV}_F(x). \label{eq:app_tv_recognizer}
\end{align}
Combining and dividing by $2$,
\[
\bigl\lVert h^{\textnormal{gen}}(\cdot\mid x) - P_D(\cdot\mid x) \bigr\rVert_{\mathrm{TV}}
\;=\; \tfrac{1}{2}\sum_y \bigl|h^{\textnormal{gen}}(y\mid x) - P_D(y\mid x)\bigr|
\;\le\; \mathcal{E}_C^{\mathrm{TV}}(x) + \mathrm{TV}_F(x),
\]
which is~\eqref{eq:tv_pointwise}. Taking $\E_X$ on both sides gives the averaged version.
\end{proof}

\section{Proof of Theorem~\ref{thm:gen_tractable}}
\label{app:soft_evidence_proof}

We prove the result for arbitrary nonnegative evidence weights and an unnormalized circuit.

\begin{theorem*}[Restatement]
Let $\mathcal S$ be smooth and decomposable over $(A_1,\ldots,A_K,Y)$ and encode a nonnegative function $\tilde P_\omega(A,Y)$. Let $w=(w_1,\ldots,w_K)$ be nonnegative attribute evidence weights and $\lambda$ be nonnegative class evidence weights. At an attribute leaf over $A_k$, substitute $\sum_b w_k(b)P_v(b)$; at a class leaf, substitute $\sum_y\lambda_yP_v(y)$. The circuit computes
\begin{equation}
F(w,\lambda)=\sum_a\sum_y\tilde P_\omega(a,y)\lambda_y\prod_{k=1}^K w_k(a_k)
\label{eq:netpoly}
\end{equation}
in $O(|\mathcal S|)$ time. At $w_k=\pi_k(\cdot\mid x)$ and $\lambda=\mathbf1$, assume $F=Z_\omega(x)>0$. One reverse pass gives all derivatives in Eq.~\eqref{eq:backward}, and hence all class probabilities and attribute marginals, in $O(|\mathcal S|)$ time.
\end{theorem*}

\begin{proof}
Let $B=(A_1,\ldots,A_K,Y)$ and use weights $u_k=w_k$ for attributes and $u_Y=\lambda$ for the class. For node $v$, write $\phi_v$ for its scope and $P_v$ for the function represented by the subgraph rooted at $v$. We prove by structural induction that its value is
\begin{equation}
r_v=\sum_{b_{\phi_v}}\left(\prod_{i\in\phi_v}u_i(b_i)\right)P_v(b_{\phi_v}).
\label{eq:soft_ih}
\end{equation}

\textbf{Leaves.} For a leaf over variable $B_i$, the substituted value is $\sum_b u_i(b)P_v(b)$, exactly Eq.~\eqref{eq:soft_ih}. This covers both attribute and class leaves.

\textbf{Product nodes.} Decomposability makes the child scopes disjoint. Multiplying the children's weighted sums therefore gives the weighted sum over their combined scope, with $P_v=\prod_c P_c$.

\textbf{Sum nodes.} Smoothness gives every child the same scope $\phi_v$. We can therefore interchange the sums:
\begin{equation}
\begin{aligned}
r_v
&=\sum_c\eta_{v,c}\sum_{b_{\phi_v}}
  \left(\prod_{i\in\phi_v}u_i(b_i)\right)P_c(b_{\phi_v})\\
&=\sum_{b_{\phi_v}}\left(\prod_{i\in\phi_v}u_i(b_i)\right)
  \sum_c\eta_{v,c}P_c(b_{\phi_v}).
\end{aligned}
\end{equation}
The final sum over children is $P_v$, proving Eq.~\eqref{eq:soft_ih}. At the root, its scope is all of $(A,Y)$, so the value is Eq.~\eqref{eq:netpoly}. No step requires normalized evidence or a normalized circuit.

\textbf{Derivatives.} Differentiating Eq.~\eqref{eq:netpoly} gives
\[
\frac{\partial F}{\partial\lambda_y}
=\sum_a\tilde P_\omega(a,y)\prod_k w_k(a_k),
\qquad
w_k(b)\frac{\partial F}{\partial w_k(b)}
=\sum_{a:\,a_k=b}\sum_y\tilde P_\omega(a,y)\lambda_y\prod_j w_j(a_j).
\]
At $w=\pi(x)$ and $\lambda=\mathbf1$, the first expression is $s_y(x)$ and the second is $Z_\omega(x)q_\omega(A_k=b\mid x)$. Dividing by $Z_\omega(x)$ proves Eq.~\eqref{eq:backward}. For positive weights, the chain rule gives the equivalent logarithmic derivatives. The scaled ordinary derivatives also cover zero evidence weights.

\textbf{Cost.} Each sum or product node requires constant work per incoming edge, and each leaf requires one operation per value of its variable. These contributions are included in $|\mathcal S|$. Reverse-mode differentiation computes all derivatives at a constant multiple of the forward cost~\citep{griewank2008evaluating}. Both passes therefore take $O(|\mathcal S|)$ time.
\end{proof}

\paragraph{Relation to prior circuit results.}
Theorem~1 of \citet{liu2024inpainting} gives the weighted-sum forward pass for a normalized circuit. The proof above also covers unnormalized scores. The composition rules of \citet{vergari2021atlas} give the same cost: a fully factorized function can be multiplied into a smooth and decomposable circuit in linear time, after which marginalization is linear~\citep{choi2020pc}. The derivative computation follows the network-polynomial approach of \citet{darwiche2003differential}. These established operations evaluate the proposed generative approximation to NPC inference.

\clearpage
\section{The inference algorithm}
\label{app:algorithm}

Algorithm~\ref{alg:gen_readout} gives the arithmetic operations for a general smooth and decomposable circuit. The implementation evaluates the corresponding log scores with logsumexp for numerical stability.

\begin{algorithm}[H]

\caption{Generative NPC inference}
\label{alg:gen_readout}
\begin{algorithmic}[1]
\REQUIRE Smooth and decomposable circuit $\mathcal S$ over $(A,Y)$ with nonnegative leaf functions $P_v$ and sum weights $\eta$; recognizer $f_\theta$; input $x$; positive evidence normalizer
\STATE Compute the recognizer's distributions $\pi_1(\cdot\mid x),\ldots,\pi_K(\cdot\mid x)$ once
\STATE $w_k\gets\pi_k(\cdot\mid x)$ for every group $k$; $\lambda\gets\mathbf1\in\mathbb R^C$
\FOR{each node $v$ in order from leaves to root}
    \IF{$v$ is a leaf over $A_k$}
        \STATE $r_v\gets\sum_b w_k(b)P_v(b)$
    \ELSIF{$v$ is a leaf over $Y$}
        \STATE $r_v\gets\sum_y\lambda_yP_v(y)$
    \ELSIF{$v$ is a product node}
        \STATE $r_v\gets\prod_{c\in\mathrm{ch}(v)}r_c$
    \ELSE
        \STATE $r_v\gets\sum_{c\in\mathrm{ch}(v)}\eta_{v,c}r_c$
    \ENDIF
\ENDFOR
\STATE $Z\gets r_{\mathrm{root}}$
\STATE Compute $\nabla_\lambda Z$ and every $\nabla_{w_k}Z$ in one reverse pass
\STATE $h^{\textnormal{gen}}(y\mid x)\gets Z^{-1}\partial Z/\partial\lambda_y$ for every class $y$
\STATE $q_\omega(A_k=b\mid x)\gets w_k(b)Z^{-1}\partial Z/\partial w_k(b)$ for every $k,b$
\STATE \textbf{return} $\arg\max_y h^{\textnormal{gen}}(y\mid x)$, all class probabilities, and all attribute marginals
\end{algorithmic}
\end{algorithm}

After the recognizer has run, the two circuit passes together cost $O(|\mathcal S|)$. A missing group uses $w_k(b)=1$ for every value, which marginalizes that group. In our EiNets, the class enters at the root layer and a forward pass returns all $C$ log scores. The reported classification timings measure that forward pass; a backward pass is needed when attribute marginals are requested.

\section{Detailed Experimental Setup}
\label{app:exp_details}

\subsection*{Datasets and attributes}

MNIST-Add, GTSRB, AwA2 and CelebA use the attribute vocabularies provided by \citet{chen2025npc}.
MNIST-Add has \npcKMnist{} groups, one for each digit, and the class is their sum.
GTSRB uses the official training images, with attribute groups for color, shape, symbol and text.
AwA2 groups describe the animal's color, surface, body and limbs.
CelebA uses \npcCelebaNAttrs{} attributes in \npcKCeleba{} groups: \npcCelebaGroupValues{}.
Each CelebA group also has a \emph{none} value. On AwA2 and CelebA, an annotation can allow several values within a group.
CelebA's \npcCCeleba{} classes are defined by pairs of complete attribute patterns.
The dataset utilities sort the patterns by frequency and pair the least frequent with the most frequent, continuing inward.

CUB-200 uses the \npcKCub{} binary attributes selected by \citet{koh2020cbm}, with the original per-image presence labels from \citet{wah2011cub}.
SUN uses \npcKSun{} binary attributes from the SUN Attribute database~\citep{sun}.
An attribute is present when its annotator vote fraction is strictly greater than $\npcSunAnnThreshold$.

\begin{table}[h]

\centering\small
\caption*{Dataset split sizes and numbers of values per attribute group. Group orders follow the descriptions above.}
\begin{tabular}{lrrrl}
\toprule
Dataset & Training & Validation & Test & Values per group \\
\midrule
MNIST-Add & \npcNTrainMnist & \npcNValMnist & \npcNTestMnist & \npcCardMaxMnist{} each \\
GTSRB & \npcNTrainGtsrb & \npcNValGtsrb & \npcNTestGtsrb & \npcCardWordsGtsrb \\
AwA2 & \npcNTrainAwa & \npcNValAwa & \npcNTestAwa & \npcCardWordsAwa \\
CelebA & \npcNTrainCeleba & \npcNValCeleba & \npcNTestCeleba & \npcCardWordsCeleba \\
CUB-200 & \npcNTrainCub & \npcNValCub & \npcNTestCub & \npcCardMaxCub{} each (binary) \\
SUN & \npcNTrainSun & \npcNValSun & \npcNTestSun & \npcCardMaxSun{} each (binary) \\
\bottomrule
\end{tabular}
\end{table}

The \npcSmallKNds{} small-$K$ datasets use $\npcSplitTrainPct/\npcSplitValPct/\npcSplitTestPct$ percent training, validation and test splits.
GTSRB, AwA2 and CelebA retain the split assignments released with the NPC dataset utilities.
MNIST-Add regenerates the digit pairs and their split using the same proportions.
CUB-200 retains its official test split and reserves \npcSplitCubValOfTrainval\% of the official training pool for validation.
SUN uses a $\npcSplitSunTrainPct/\npcSplitSunValPct/\npcSplitSunTestPct$ percent split.
The CUB-200 and SUN splits use random seed 42.

CUB-200 and CelebA supervise the recognizer with class-level attribute targets computed from training annotations.
For CUB-200, an attribute is present in a class target when more than half of that class's training images have it.
For CelebA, each group takes the value with the highest mean annotation probability within the class.
The other datasets use each image's annotation; GTSRB and AwA2 provide the same annotation for all images of a class.

\subsection{Comparisons across training seeds}
\label{app:paired}
For paired comparisons, we compute the difference between two measurements for each training seed. We report the mean and sample standard deviation of these differences. A difference is \emph{consistent} when the differences are all positive or all negative and the absolute mean exceeds their standard deviation. For an individual result, the reported standard deviation is calculated from that result across seeds. Differences quoted without uncertainty compare mean values. With \npcNSeeds{} seeds, this criterion summarizes the observed runs; it does not establish statistical significance.

\subsection{Model configurations}

\paragraph{Circuit architecture.} We use Einsum Networks (EiNets)~\citep{peharz2020einsum} from
\texttt{simple-einet}~\citep{braun2021simpleeinet}, with its \texttt{einsum} sum layer.
Each sum layer weights all pairs of channels from its two child regions.
The class variable enters at the root layer, so one forward pass returns all $C$ scores.
Theorem~\ref{thm:gen_tractable} and Algorithm~\ref{alg:gen_readout} also cover circuits with the class variable elsewhere.

The region graph follows the RAT-SPN template~\citep{peharz2020ratspn}.
Disjoint leaf regions are combined into larger regions until they cover all attributes, ensuring decomposability; sums combine nodes with the same scope, ensuring smoothness.
For depth $D\ge2$, $N_S$ sum channels, $N_L$ leaf channels, $R$ repetitions, and $m=\max_k m_k$, circuit size is
$O(KN_LmR+R2^DN_S(N_L^2+N_S^2)+RN_S^2C)$.
Since $2^D\le K$, this is linear in $K$ when the other sizes are fixed.
At $D=1$, the class layer combines leaves directly and the size is $O(KN_LmR+RN_L^2C)$.
Softmax parameterizations normalize sum weights and each categorical leaf's probabilities.

% Generated by analysis/paper1/emit_config_tables.py. Do not edit by hand.
\begin{table}[h]
\centering
\caption{Recognizer configurations and parameter counts from Stage-1 checkpoints.
$d_{\mathrm{feat}}$ is the backbone feature dimension; $d_{\mathrm{hidden}}$ is the hidden width of each attribute head.
A zero hidden width denotes a linear head.}
\label{tab:neural_config}
\begin{tabular}{lccccc}
\toprule
Dataset & Backbone & $d_\text{feat}$ & $d_\text{hidden}$ & Backbone params & Head params \\
\midrule
MNIST-Add & ResNet-34 & 512 & 128 & 21.30M & 133.9K \\
GTSRB & ResNet-34 & 512 & 128 & 21.30M & 268.2K \\
AwA2 & ResNet-34 & 512 & 128 & 21.30M & 266.7K \\
CelebA & ResNet-34 & 512 & 128 & 21.30M & 330.0K \\
CUB-200 & ResNet-50 & 2048 & 0 & 23.56M & 459.0K \\
SUN & ResNet-50 & 2048 & 256 & 23.56M & 53.56M \\
\bottomrule
\end{tabular}
\end{table}

% Generated by analysis/paper1/emit_config_tables.py. Do not edit by hand.
\begin{table}[h]
\centering
\caption{Circuit configurations and parameter counts from Stage-2 checkpoints.
$D$ is depth, $N_S$ the number of sum channels, $N_L$ the number of leaf channels, and $R$ the number of repetitions.
At depth one, the class layer combines leaves directly, so $N_S$ does not apply.
All three seeds use the same sizes.}
\label{tab:einet_config}
\begin{tabular}{lccccc}
\toprule
Dataset & $D$ & $N_S$ & $N_L$ & $R$ & EiNet params \\
\midrule
MNIST-Add & 1 & n/a & 80 & 40 & 4.93M \\
GTSRB & 2 & 40 & 40 & 20 & 4.02M \\
AwA2 & 2 & 5 & 8 & 60 & 133.7K \\
CelebA & 2 & 8 & 6 & 20 & 178.5K \\
CUB-200 & 5 & 8 & 4 & 30 & 693.8K \\
SUN & 5 & 8 & 4 & 20 & 1.13M \\
\bottomrule
\end{tabular}
\end{table}

Tables~\ref{tab:neural_config} and~\ref{tab:einet_config} give the recognizer's and the circuit's
configuration per benchmark, with parameter counts measured from the checkpoints.

\subsection{Training configuration}

\paragraph{Training stages.} Stage~1 trains the recognizer on attributes.
Stage~2 trains the circuit on ten attribute vectors sampled per training image from the Stage-1 recognizer.
Stage~2a maximizes their joint likelihood with the class labels and keeps the final epoch.
Stage~2b minimizes class cross-entropy, with the loss scale described in Appendix~\ref{app:stage3}, and selects the epoch with highest validation class accuracy, using one sampled vector per validation image.
Validation runs in the first three epochs and every second epoch thereafter.
Stage~3 fine-tunes both modules and selects by validation accuracy under the inference rule used in its objective.
All stages run for the prescribed number of epochs.
Table~\ref{tab:recipe} gives the base optimizer settings. Weight decay is
$4{\times}10^{-5}$ in Stage~1, none in Stage~2 and $10^{-3}$ in Stage~3. Batch size is 1024 in Stage~1
(256 on CUB-200 and SUN), 256 in Stage~2 and 64 in Stage~3. Stage~2b uses a learning rate of 0.001 on SUN,
and in Stage~3 the circuit and recognizer learning rates are $2{\times}10^{-3}$ and $2{\times}10^{-4}$ on CUB-200 and
$10^{-3}$ and $10^{-4}$ on SUN.

\begin{table}[h]

\centering
\small
\caption{Base training settings; dataset-specific rates and batch sizes are given in the text.
Stage~1 uses ReduceLROnPlateau (factor 0.1, patience 10); Stages~2b and 3 use cosine schedules.
A dash denotes a module that is not trained in that stage. The Stage-3 loss includes attribute supervision.}
\label{tab:recipe}
\begin{tabular}{llccrl}
\toprule
Stage & Optimizer & Circuit LR & Recognizer LR & Epochs & Loss \\
\midrule
1 & SGD, momentum 0.9 & --- & 0.01 & 150 & per-group CE or BCE \\
2a & Adam & 0.01 & --- & 50 & $-\log \tilde{P}_\omega(a,y)$ \\
2b & Adam & 0.005 & --- & 200 & class-conditional CE \\
3 & AdamW & $5{\times}10^{-5}$ & $5{\times}10^{-6}$ & 150 & Eq.~\eqref{eq:stage3_objective} \\
\bottomrule
\end{tabular}
\end{table}

\paragraph{Attribute supervision.} Stage~1 averages the loss over attribute groups.
It uses categorical cross-entropy, divided by the natural logarithm of the group's cardinality.
AwA2 instead uses binary cross-entropy for each value because a group can have several annotated values.

\paragraph{Image preprocessing.} CUB-200 and SUN use ResNet-50~\citep{he2016resnet} with torchvision's
\texttt{IMAGENET1K\_V2} weights. CUB-200 follows \citet{koh2020cbm}: ColorJitter,
RandomResizedCrop, and horizontal flips during training. Validation and test images are center-cropped
without resizing the raw images.
SUN resizes the whole image in every split because its attributes describe the scene.
Both use 299-pixel inputs and channel normalization with mean 0.5 and standard deviation 2.
The four small-$K$ benchmarks use ResNet-34, 224-pixel resizing, and ToTensor without augmentation or normalization.
The attribute heads are specified in Table~\ref{tab:neural_config}.

Stages~2b and 3 clip gradients to norm $5.0$; Stage~3 clips the circuit and recognizer parameters together.
Between Stages~2a and 2b, the trainer replaces non-finite logits and clamps leaf and sum logits to $[-20,20]$.

\subsubsection{The Stage-3 objective}
\label{app:stage3}
For our method, the complete Stage-3 loss is
\begin{equation}
\mathcal{L} = -\log \mathrm{softmax}_y\bigl(\rho\log s(x)\bigr)
\;+\; \lambda_c \, \frac{1}{K}\sum_{k=1}^{K} \mathrm{CE}\bigl(\pi_k(\cdot\mid x),\, t_k\bigr),
\label{eq:stage3_objective}
\end{equation}
where $s(x)$ contains the scores from Eq.~\eqref{eq:class_score} and $t_k$ is the target distribution for group $k$.
When several values are annotated, $t_k$ is uniform over those values.
We use $\lambda_c=1$.
The class-loss scale is $\rho=1$ on the four small-$K$ benchmarks and $\rho=e^t$ on CUB-200 and SUN.
For the CUB-200 and SUN comparisons in Table~\ref{tab:accuracy}, both methods load the same selected Stage-2 checkpoint within each seed. Each initializes $t=0$ at the start of Stage~3 and learns its own scale. Appendix~\ref{app:scale_control} tests the effect of fixing that scale at one.
For fixed scores, a positive scale leaves the predicted class unchanged; learning with that scale can still affect the fitted model.
Appendix~\ref{app:objective} compares these objectives.

Before class-specific weighting, each EiNet output sums to one over attributes.
Normalizing these outputs jointly gives a uniform class prior.
The CUB-200 configuration additionally learns a separate positive weight for each class, allowing a nonuniform prior.
Remark~\ref{rem:unnormalized} explains why the common normalizing constant need not be computed for prediction.

\paragraph{Differences from prior NPC training.} \citet{chen2025npc} train with enumerated discriminative inference.
Their released implementation freezes the circuit during Stage~3, although their main text describes updating both modules.
It learns circuit structure with LearnSPN and fits the parameters to one annotation-derived attribute vector per training image, sampling uniformly when a group lists several values.
We use a fixed EiNet region graph, train Stage~2 on recognizer samples, and update both modules in Stage~3.
The objectives in Table~\ref{tab:objective} use this same architecture and initialization, so that comparison does not change these choices.

\paragraph{Test-time evaluation.} Accuracy evaluation uses batches of \npcEvalBatchSmall{} on the four small-$K$ benchmarks and \npcEvalBatchLarge{} on CUB-200 and SUN.
Generative and enumerated inference are deterministic.
For sampled inference, we average the results of \npcNMcSeeds{} Monte Carlo seeds within each training seed before reporting the mean and standard deviation across trained models.
On the small-$K$ benchmarks, sampling floors attribute probabilities at $10^{-8}$; CUB-200 and SUN use no sampling floor.
The generative implementation pads categorical leaves to a common width and clamps evidence at $10^{-45}$ before taking logarithms.
Where enumeration is feasible, its weighted joint sum agrees with the forward pass to within $\npcVerifyMaxAbs$ in log space under the same clamp.

\paragraph{Timing.} Table~\ref{tab:timing} measures circuit inference at batch size \npcTimingBatch{} on cached recognizer outputs.
Each procedure runs once before timing to exclude initialization.
The final column separately reports image loading and recognizer evaluation, which are shared by all three procedures on a fixed checkpoint.
Adding this shared cost reduces speedup ratios relative to the circuit-only comparison.

% Generated by analysis/paper1/emit_timing_table.py. Do not edit by hand; regenerate with
% scripts/p1_rebuild_paper.sh, which reads the run artifacts.
\begin{table}[!h]
\centering
\small
\setlength{\tabcolsep}{5pt}
\caption{Circuit inference time in seconds for the full test split, mean $\pm$ standard deviation over 3 training seeds.
The final column reports image loading and recognizer evaluation, excluded from the circuit times.
Enumeration is infeasible on CUB-200 and SUN.}
\label{tab:timing}
\begin{tabular}{lrrrrrr}
\toprule
Dataset & $K$ & $\prod_k m_k$ & Disc-Enum & Generative & Disc-MC & Images + recognizer \\
\midrule
MNIST-Add & 2 & $10^{2}$ & 0.020 $\pm$ 0.001 & 0.064 $\pm$ 0.002 & 8.34 $\pm$ 0.14 & 1.78 $\pm$ 0.04 \\
GTSRB & 4 & $3{,}120$ & 0.040 $\pm$ 0.004 & 0.056 $\pm$ 0.003 & 8.79 $\pm$ 0.31 & 2.74 $\pm$ 0.18 \\
AwA2 & 4 & $3{,}402$ & 0.034 $\pm$ 0.003 & 0.052 $\pm$ 0.003 & 8.22 $\pm$ 0.12 & 11.46 $\pm$ 1.75 \\
CelebA & 5 & $108$ & 0.092 $\pm$ 0.003 & 0.255 $\pm$ 0.002 & 50.21 $\pm$ 0.29 & 16.72 $\pm$ 0.51 \\
CUB-200 & 112 & $2^{112}$ & \textit{infeasible} & 0.240 $\pm$ 0.023 & 121.91 $\pm$ 9.16 & 10.50 $\pm$ 0.29 \\
SUN & 102 & $2^{102}$ & \textit{infeasible} & 0.041 $\pm$ 0.003 & 19.63 $\pm$ 0.63 & 2.46 $\pm$ 0.49 \\
\bottomrule
\end{tabular}
\end{table}

\subsubsection{Cost of enumeration}
\label{app:timing_accounting}
The table of $P_\omega(Y\mid a)$ is independent of the image.
Enumeration builds it once per test split, then contracts it with each input's attribute probabilities.
This reuses the circuit evaluations but still stores $C\prod_k m_k$ entries and sums over all assignments for each input.
Enumeration takes $\npcEnumOverGenMin$ to $\npcEnumOverGenMax$ times the generative circuit time on the \npcEnumFeasibleNds{} feasible benchmarks.
Relative to generative inference, enumeration costs \npcEnumSplitClause{} in Table~\ref{tab:timing}.
These timings vary across runs. In a second run on GTSRB, the mean time for enumeration exceeded that of generative inference, but the difference was smaller than the standard deviation of the paired differences across seeds.
CUB-200 and SUN have $\npcProdCub$ and $\npcProdSun$ assignments, respectively, so the table is infeasible; our method remains linear in circuit size.

\paragraph{Monte Carlo sample count.}
\label{app:mc_budget}
Each draw estimates $P_\omega(y\mid A)\in[0,1]$.
Hoeffding's inequality and a union bound over $C$ classes give the sufficient budget
\[
n \ge \frac{\log(2C/\delta)}{2\varepsilon^2}
\]
for all estimated class probabilities at one input to be within $\varepsilon$ of discriminative inference with probability at least $1-\delta$.
We use $\varepsilon=\npcHoeffEps$, $\delta=\npcHoeffDelta$, and at least \npcHoeffFloor{} draws.
The resulting counts are listed in Table~\ref{tab:accuracy}.
This guarantee concerns probability estimates, not classification accuracy or agreement with generative inference.
For $\varepsilon=\npcHoeffTightEps$, the sufficient counts would be \npcHoeffTightMin{} to \npcHoeffTightMax{}.
Figure~\ref{fig:mc_ablation} also tests smaller budgets directly.

\subsubsection{Sample-count sweep}
\label{app:mc_sweep}
Figure~\ref{fig:mc_ablation} uses the seed-\npcAblSeed{} checkpoint trained with our generative objective on each benchmark.
It varies only the number of samples at test time.
MNIST-Add and GTSRB are already within \npcAblParityTol{} percentage points of generative inference at one draw.
Among the remaining benchmarks, CelebA reaches this tolerance at $n=\npcAblSstarCeleba$.
Its complete inference pass, including the recognizer, takes $\npcAblRatioCeleba\times$ the generative time at batch size \npcAblBatch{}; the sampling component alone takes $\npcAblMargRatioCeleba\times$.
AwA2, CUB-200, and SUN remain below that tolerance at the largest tested budgets: \npcAblNoParityAwa{}, \npcAblNoParityCub{}, and \npcAblNoParitySun{} draws.

The legend reports $\bar\pi_{\max}=\frac{1}{NK}\sum_{i,k}\max_b\pi_k(b\mid x_i)$, the mean largest probability in an attribute group.
The near-deterministic recognizers on MNIST-Add and GTSRB explain why one draw suffices there.
Across the other benchmarks, this statistic alone does not order the accuracy gaps.
Moreover, sampling converges to discriminative inference, which can differ from the generative predictor even with infinitely many draws.
The figure therefore reflects both sampling error and the change in inference rule; Table~\ref{tab:objective} separately compares training objectives.

\paragraph{DNN and CBM baselines.}
\label{app:baselines}
Both baseline designs follow \citet{chen2025npc}.
The DNN maps backbone features to classes with a linear head.
The joint CBM uses a linear class head on attribute logits and trains both heads together.
We evaluate the released baseline configurations, softmax cross-entropy variants, and ResNet-50 variants for CUB-200 and SUN.
Table~\ref{tab:accuracy} reports the configuration with highest mean test accuracy for each baseline.
Within each configuration, the training epoch is selected by validation accuracy.

The reported baselines use ResNet-34 on the four small-$K$ datasets and ResNet-50 on CUB-200 and SUN.
Training uses SGD for 150 epochs, batch size 256, learning rate 0.01, momentum 0.9, and weight decay $4\times10^{-5}$.
ReduceLROnPlateau reduces the learning rate by a factor of 0.1 after 10 epochs without improvement.
The joint CBM uses class cross-entropy plus attribute binary cross-entropy with weight one.
The small-$K$ baselines resize to $224\times224$ and apply ToTensor without normalization or augmentation.
CUB-200 uses the training augmentation of \citet{koh2020cbm} at 299 pixels.
For the ResNet-50 CUB-200 baselines, test evaluation takes a 299-pixel center crop of the raw image.
\npcBlCubValidation
SUN resizes the whole image to 299 pixels.
Both use channel mean 0.5 and standard deviation 2.

For CUB-200, NPC uses the attribute column selected by \citet{koh2020cbm}; the DNN and joint-CBM baseline runs use the original NPC utilities, with the CBM supervised on their attribute column.
The two attribute vocabularies share \npcPubKohCubAttrShared{} of \npcKCub{} attributes and use different binarization rules.
This difference should be considered when comparing the NPC and joint CBM.

\section{Stage-3 objectives and attribute accuracy}
\label{app:objective}

\paragraph{Comparison protocol.} Table~\ref{tab:objective} crosses three training objectives with three inference rules.
For each dataset and seed, all feasible training runs start from the same Stage-1 recognizer and Stage-2 circuit, update both modules, and retain attribute supervision with $\lambda_c=1$.
Each run selects its checkpoint by validation accuracy under its corresponding inference.
On the four small-$K$ benchmarks, the matched entries also appear in Table~\ref{tab:accuracy}.
For CUB-200 and SUN, Table~\ref{tab:objective} and the analyses in Appendices~\ref{app:bound_eval} to~\ref{app:calib_stage3} use a separate set of checkpoints. These runs restore the selected Stage-2 circuit weights but retain the final Stage-2 class prior and scale where applicable. Gen continues learning the scale and Disc-MC uses unit scale.
Within each row of Table~\ref{tab:objective}, only the inference rule changes. Table~\ref{tab:accuracy} compares training objectives under the same scale policy.

\paragraph{Training and inference mismatch.} The two predictors average different quantities, so switching inference after training can lower accuracy.
On AwA2, the enumeration-trained model achieves \npcObjMatchedEnumAwa\% with enumerated inference and \npcObjEnumAwa\% with generative inference.
The generative-trained model achieves \npcObjExactAwa\% with generative inference and \npcEnumAwa\% with enumeration.
The effect is small on MNIST-Add and GTSRB, while CelebA has cases where a different inference rule is slightly more accurate.
Thus, the table supports using the training and inference rule together in most comparisons, without suggesting that the predictors are interchangeable.
Appendix~\ref{app:calib_stage3} tests adapting a pretrained checkpoint by short fine-tuning.

\paragraph{Computational cost and loss scale.} The circuit computation in the generative objective costs $O(|\mathcal S|)$ per input.
The enumerated objective must recompute the conditional table after each parameter update, costing $O(\prod_km_k\cdot|\mathcal S|)$.
The sampled objective uses \npcObjVerifyCondSamples{} draws and the estimator in Eq.~\eqref{eq:obj_samp}.
Its importance weights allow class gradients to reach the recognizer.
The logarithm introduces finite-sample bias, which decreases as $O(1/n)$ under the delta-method approximation when the target class probability stays away from zero.

\paragraph{Attribute accuracy.} The last column of Table~\ref{tab:objective} measures the recognizer against its annotation targets; the Stage-1 reference is shown below each dataset name.
A group prediction is correct when its most likely value is included in the annotation, and accuracy is averaged over images and groups.
With $\lambda_c=1$, mean attribute accuracy remains close to Stage~1 across all \npcNDatasets{} benchmarks. It rises on MNIST-Add, GTSRB, and CUB-200, and falls on AwA2, CelebA, and SUN. The largest decrease is on SUN, from \npcAttrBeforeSun\% to \npcAttrAfterSun\%. Thus class fine-tuning changes attribute accuracy only modestly in these tests.
These measurements assess the retained attribute predictions; they do not establish that the recognizer probabilities are calibrated.
Appendix~\ref{app:benefits} tests whether the trained NPC remains useful when attributes are withheld or replaced.

% Generated by analysis/paper1/emit_arm_tables.py. Do not edit by hand; regenerate with
% scripts/p1_rebuild_paper.sh, which reads the run artifacts.
\begin{table}[t]
\centering
\small
\setlength{\tabcolsep}{4pt}
\caption{Class and attribute accuracy (\%) for three Stage-3 objectives, each with $\lambda_c=1$.
Every row evaluates one trained model under all feasible inference rules.
Values are means $\pm$ standard deviations over 3 training seeds.
If Appendix~\ref{app:paired}'s rule distinguishes any inferences in a row, bold marks those not outperformed by another.
A dash or \emph{infeasible} denotes an attribute space too large to enumerate.}
\label{tab:objective}
\resizebox{\columnwidth}{!}{%
\begin{tabular}{llcccc}
\toprule
& & \multicolumn{3}{c}{Class accuracy} & Attribute \\
\cmidrule(lr){3-5}
Dataset & Stage-3 objective & Gen & Disc-Enum & Disc-MC & accuracy \\
\midrule
MNIST-Add & generative (ours) & 98.98 $\pm$ 0.12 & 98.95 $\pm$ 0.07 & 98.95 $\pm$ 0.09 & 99.5 $\pm$ 0.0 \\
\hspace{0.5em}\footnotesize (Stage 1: 99.4) & enumerated \citep{chen2025npc} & 98.92 $\pm$ 0.03 & 98.91 $\pm$ 0.05 & 98.91 $\pm$ 0.04 & 99.5 $\pm$ 0.0 \\
 & sampled & \textbf{98.91 $\pm$ 0.16} & 98.83 $\pm$ 0.23 & \textbf{98.84 $\pm$ 0.22} & 99.4 $\pm$ 0.1 \\
\midrule
GTSRB & generative (ours) & 99.93 $\pm$ 0.04 & 99.93 $\pm$ 0.04 & 99.94 $\pm$ 0.04 & 100.0 $\pm$ 0.0 \\
\hspace{0.5em}\footnotesize (Stage 1: 99.9) & enumerated \citep{chen2025npc} & 99.93 $\pm$ 0.05 & 99.93 $\pm$ 0.05 & 99.94 $\pm$ 0.04 & 100.0 $\pm$ 0.0 \\
 & sampled & 99.91 $\pm$ 0.01 & 99.91 $\pm$ 0.01 & 99.92 $\pm$ 0.01 & 100.0 $\pm$ 0.0 \\
\midrule
AwA2 & generative (ours) & \textbf{87.15 $\pm$ 1.76} & 82.11 $\pm$ 4.44 & 81.99 $\pm$ 4.13 & 97.9 $\pm$ 0.0 \\
\hspace{0.5em}\footnotesize (Stage 1: 98.7) & enumerated \citep{chen2025npc} & 79.09 $\pm$ 0.23 & \textbf{89.44 $\pm$ 0.22} & \textbf{89.42 $\pm$ 0.18} & 97.5 $\pm$ 0.1 \\
 & sampled & 78.93 $\pm$ 1.11 & \textbf{89.38 $\pm$ 0.27} & \textbf{89.40 $\pm$ 0.19} & 97.6 $\pm$ 0.1 \\
\midrule
CelebA & generative (ours) & 34.57 $\pm$ 0.10 & \textbf{34.77 $\pm$ 0.13} & 34.67 $\pm$ 0.09 & 80.4 $\pm$ 0.3 \\
\hspace{0.5em}\footnotesize (Stage 1: 81.2) & enumerated \citep{chen2025npc} & 34.03 $\pm$ 0.17 & \textbf{34.93 $\pm$ 0.19} & \textbf{34.87 $\pm$ 0.15} & 80.7 $\pm$ 0.0 \\
 & sampled & 34.15 $\pm$ 0.28 & \textbf{34.90 $\pm$ 0.03} & 34.85 $\pm$ 0.06 & 80.8 $\pm$ 0.1 \\
\midrule
CUB-200 & generative (ours) & \textbf{79.18 $\pm$ 1.12} & --- & 76.60 $\pm$ 1.80 & 96.0 $\pm$ 0.4 \\
\hspace{0.5em}\footnotesize (Stage 1: 95.3) & enumerated \citep{chen2025npc} & \multicolumn{4}{c}{\textit{infeasible}} \\
 & sampled & 67.52 $\pm$ 1.67 & --- & \textbf{69.17 $\pm$ 1.93} & 96.8 $\pm$ 0.0 \\
\midrule
SUN & generative (ours) & \textbf{32.17 $\pm$ 2.03} & --- & 14.08 $\pm$ 1.24 & 94.2 $\pm$ 0.4 \\
\hspace{0.5em}\footnotesize (Stage 1: 96.0) & enumerated \citep{chen2025npc} & \multicolumn{4}{c}{\textit{infeasible}} \\
 & sampled & 12.25 $\pm$ 2.66 & --- & \textbf{13.70 $\pm$ 2.64} & 94.2 $\pm$ 0.4 \\
\bottomrule
\end{tabular}}
\end{table}

\section{Evaluating the error bound}
\label{app:bound_eval}

We examine how the bound can help diagnose errors on annotated data and give a sufficient condition for correct prediction after attribute correction. We also explain the limitations of using it to detect errors without test annotations.

\paragraph{Reference distribution.}
The terms in Theorem~\ref{thm:tv_main} involve unknown data distributions, so we construct a reference from test annotations and labels. Let $S(x)$ contain all attribute assignments allowed by the annotation of $x$, let $y(x)$ be its observed class, and let $V=\bigcup_x S(x)$. Each annotation specifies one assignment on MNIST-Add, GTSRB, CUB-200, and SUN. Some AwA2 and CelebA annotations permit several assignments. We give each allowed assignment equal weight $u_x(a)$. The empirical class distribution $r(y\mid a)$ is the fraction of the weight for assignment $a$ that comes from inputs of class $y$. For $N$ test inputs,
\begin{align*}
u_x(a)&=\frac{\mathbf1[a\in S(x)]}{|S(x)|},
\qquad
r(y\mid a)=\frac{\sum_x u_x(a)\mathbf1[y(x)=y]}{\sum_x u_x(a)}
\quad(a\in V),\\
\widehat P_D(x,a,y)&=\frac{u_x(a)r(y\mid a)}{N},
\qquad
\widehat P_D(y\mid x)=\sum_a u_x(a)r(y\mid a).
\end{align*}
For single-vector annotations, if an assignment occurs on three images of one class and one image of another, $r$ assigns probabilities $3/4$ and $1/4$ to those classes. The reference preserves the annotation-based attribute and class frequencies and satisfies attribute sufficiency by construction. Its class distribution at $x$ can mix labels when an allowed assignment occurs in several classes. Thus the measured distance is to $\widehat P_D(Y\mid x)$, which need not be a point mass on $y(x)$. We use unsmoothed counts and evaluate the bound for this explicitly defined reference.

\paragraph{Computing the terms.}
In this appendix, the error terms use $\widehat P_D$ in place of $P_D$. Since $\widehat P_D(a\mid x)=u_x(a)$ vanishes outside $V$,
\begin{align*}
\mathrm{TV}_F(x)
&=\tfrac12\left(\sum_{a\in V}|q_\omega(a\mid x)-u_x(a)|
       +1-\sum_{a\in V}q_\omega(a\mid x)\right),\\
\mathcal E_C^{\mathrm{TV}}(x)
&=\sum_{a\in V}q_\omega(a\mid x)
       \lVert P_\omega(Y\mid a)-r(Y\mid a)\rVert_{\mathrm{TV}}.
\end{align*}
Assignments outside $V$ have no empirical class frequencies. As in Section~\ref{sec:tv}, we define their conditional error as zero and account for their probability in the attribute term. We evaluate $\tilde P_\omega(a)$ once for each $a\in V$ and use the soft-evidence normalizer to compute $q_\omega(a\mid x)$.

The proof also gives a smaller attribute term after mapping attributes to classes:
\begin{align*}
\mathrm{TV}_F^Y(x)
&:=\left\lVert\sum_a q_\omega(a\mid x)\widehat P_D(\cdot\mid a)
          -\widehat P_D(\cdot\mid x)\right\rVert_{\mathrm{TV}}
\le\mathrm{TV}_F(x),\\
\lVert h^{\textnormal{gen}}(\cdot\mid x)-\widehat P_D(\cdot\mid x)\rVert_{\mathrm{TV}}
&\le\mathrm{TV}_F^Y(x)+\mathcal E_C^{\mathrm{TV}}(x).
\end{align*}
This term can be smaller when differences between attribute distributions have little effect on the class distribution.

\begin{table}[h]

\centering\small
\caption{Error terms for the annotation-based reference $\widehat P_D$, averaged over test inputs and \npcNSeeds{} seeds. LHS is $\lVert h^{\textnormal{gen}}(\cdot\mid x)-\widehat P_D(\cdot\mid x)\rVert_{\mathrm{TV}}$. The final column is the posterior probability of the observed attribute support $V$. Both bounds hold on all evaluated inputs.}
\label{tab:bound_eval}
\setlength{\tabcolsep}{4pt}
\begin{tabular}{lccccccc}
\toprule
& LHS & $\mathrm{TV}_F$ & $\mathrm{TV}_F^Y$ & $\mathcal{E}_C^{\mathrm{TV}}$ & $\mathrm{TV}_F + \mathcal{E}_C^{\mathrm{TV}}$ & $\mathrm{TV}_F^Y + \mathcal{E}_C^{\mathrm{TV}}$ & $q_\omega(V\mid x)$\\
\midrule
MNIST-Add & \npcBdLhsMnist & \npcBdFMnist & \npcBdFyMnist & \npcBdEcMnist & \npcBdRhsMnist & \npcBdRhsYMnist & \npcBdCoverMnist\\
GTSRB & \npcBdLhsGtsrb & \npcBdFGtsrb & \npcBdFyGtsrb & \npcBdEcGtsrb & \npcBdRhsGtsrb & \npcBdRhsYGtsrb & \npcBdCoverGtsrb\\
AwA2 & \npcBdLhsAwa & \npcBdFAwa & \npcBdFyAwa & \npcBdEcAwa & \npcBdRhsAwa & \npcBdRhsYAwa & \npcBdCoverAwa\\
CelebA & \npcBdLhsCeleba & \npcBdFCeleba & \npcBdFyCeleba & \npcBdEcCeleba & \npcBdRhsCeleba & \npcBdRhsYCeleba & \npcBdCoverCeleba\\
CUB-200 & \npcBdLhsCub & \npcBdFCub & \npcBdFyCub & \npcBdEcCub & \npcBdRhsCub & \npcBdRhsYCub & \npcBdCoverCub\\
SUN & \npcBdLhsSun & \npcBdFSun & \npcBdFySun & \npcBdEcSun & \npcBdRhsSun & \npcBdRhsYSun & \npcBdCoverSun\\
\bottomrule
\end{tabular}
\end{table}

\paragraph{Results.}
Both inequalities hold on every evaluated input across all \npcNDatasets{} benchmarks. Their usefulness depends on how small their right-hand sides are (Table~\ref{tab:bound_eval}). On MNIST-Add and GTSRB, the reference agrees with the observed labels and both mean bounds match the measured TV distance to the reported precision. The original bound has a mean above one on the remaining benchmarks. Since TV is at most one, those mean bounds are vacuous. The tighter bound has means $\npcBdRhsYAwa$ on AwA2 and $\npcBdRhsYCub$ on CUB-200, compared with measured distances $\npcBdLhsAwa$ and $\npcBdLhsCub$. Its mean still exceeds one on CelebA and SUN.

The original attribute term counts differences between complete attribute distributions, including differences that have little effect on class probabilities. Mapping attributes to classes reduces this term substantially on AwA2, but less on CelebA, where both bounds remain above one in mean. On CUB-200 and SUN, $q_\omega$ gives little probability to each input's annotated vector, making $\mathrm{TV}_F$ close to one. CUB-200 also places most probability outside the observed support $V$. There we set the reference class conditional equal to the circuit's, so those assignments contribute zero circuit error. The tighter bound is consequently close to the measured class distance, but this does not establish that the circuit is accurate on unobserved assignments. CUB-200 also uses class summaries for recognizer supervision, whereas this evaluation uses per-image annotations.

\paragraph{Using the bound for diagnosis.}
The same evaluation could help guide model development on validation data with attribute annotations and class labels. A large circuit term suggests inspecting the circuit's attribute-to-class probabilities. A large attribute term suggests inspecting attribute inference; this includes both the recognizer and the circuit's reweighting, since $q_\omega$ depends on both. On MNIST-Add, for example, most of the bound comes from the attribute term (Table~\ref{tab:bound_eval}). Such estimates must be interpreted with their annotation coverage: CUB-200's small circuit term gives no evidence about its class conditional outside $V$. The terms can suggest what to investigate, but do not determine whether more training will help. We have not evaluated a rule for choosing which module to train from these estimates.

\paragraph{A sufficient condition after full correction.}
Suppose a user supplies a fully specified true attribute vector $a^\star$. Set $w_k(b)=\mathbf1[b=a_k^\star]$. Positive circuit scores then give $q_\omega(a^\star\mid x)=1$. If $P_D(A\mid x)$ is also concentrated on $a^\star$, the attribute error is zero and
\[
\lVert h^{\textnormal{gen}}(\cdot\mid x)-P_D(\cdot\mid a^\star)\rVert_{\mathrm{TV}}
=\lVert P_\omega(\cdot\mid a^\star)-P_D(\cdot\mid a^\star)\rVert_{\mathrm{TV}}
=\mathrm{TV}_C(a^\star).
\]
If $a^\star$ determines the class $y^\star$, then
$\mathrm{TV}_C(a^\star)=1-P_\omega(y^\star\mid a^\star)$.
Consequently, $\mathrm{TV}_C(a^\star)<1/2$ guarantees a correct prediction. The condition is sufficient: a multiclass prediction can also be correct with probability below $1/2$.

Table~\ref{tab:correction} evaluates full replacement using the annotation targets supplied to each recognizer during training. The circuit term uses the observed label frequencies for each vector. The table reports the fraction below $1/2$ without filtering for label uniqueness; this fraction is a correctness certificate only for vectors that determine the label. Every input satisfies both conditions on MNIST-Add and GTSRB. The threshold alone is met by $\npcBcCertCeleba\%$ on CelebA, $\npcBcCertCub\%$ on CUB-200, and $\npcBcCertSun\%$ on SUN. All CUB-200 predictions below the threshold are correct in the evaluation. For annotations shared by several classes, proximity to label frequencies alone does not guarantee the label of an individual example. AwA2 is omitted because its annotations permit multiple assignments.

\begin{table}[H]

\centering\small
\caption{Circuit error and class accuracy after replacing every attribute group with its annotation. Targets are per-image on MNIST-Add, GTSRB, and SUN, and class summaries on CUB-200 and CelebA. $\mathrm{TV}_C$ uses label frequencies for each annotated vector. The last row counts all inputs below the threshold; a correctness guarantee additionally requires the vector to determine the class. AwA2 is omitted because its annotations permit multiple assignments. Means over \npcNSeeds{} seeds.}
\label{tab:correction}
\begin{tabular}{lccccc}
\toprule
& MNIST-Add & GTSRB & CelebA & CUB-200 & SUN\\
\midrule
mean $\mathrm{TV}_C(a^\star)$ & \npcBcEcMnist & \npcBcEcGtsrb & \npcBcEcCeleba & \npcBcEcCub & \npcBcEcSun\\
accuracy after correction (\%) & \npcBcAccMnist & \npcBcAccGtsrb & \npcBcAccCeleba & \npcBcAccCub & \npcBcAccSun\\
$\mathrm{TV}_C<1/2$ (\%) & \npcBcCertMnist & \npcBcCertGtsrb & \npcBcCertCeleba & \npcBcCertCub & \npcBcCertSun\\
\bottomrule
\end{tabular}
\end{table}

\paragraph{Error detection without test annotations.}
Theorem~\ref{thm:tv_main} holds for each input, but its terms require unknown data distributions.
A possible circuit-error score uses class frequencies $r_{\mathrm{val}}(Y\mid a)$ estimated from validation annotations and labels, with the weighting defined above.
Let $V_{\mathrm{val}}$ contain the assignments allowed by those annotations. We can compute
\[
s_C(x)=\sum_{a\in V_{\mathrm{val}}}q_\omega(a\mid x)
\lVert P_\omega(Y\mid a)-r_{\mathrm{val}}(Y\mid a)\rVert_{\mathrm{TV}}.
\]
This partial sum can be biased because it omits unseen assignments and uses estimated class frequencies.
A small score can reflect missing validation coverage, rather than a small circuit error.
Reweighting the observed assignments cannot recover conditional errors for assignments with no validation labels.
The score also omits the attribute-error term: an accurate circuit can still receive incorrect attribute predictions.
It therefore does not provide a correctness guarantee.
Developing and validating estimates of both bound terms for error detection remains future work.

\section{Partial evidence, intervention and attribute inference}
\label{app:benefits}

\paragraph{Models.} We compare NPC with the joint, sequential, and independent CBMs of \citet{koh2020cbm}, using the same backbone and data splits. NPC and the joint CBM fine-tune their attribute and class predictors together. The joint CBM has a linear head that reads attribute logits. The sequential CBM uses our frozen Stage-1 recognizer and trains its head on the logarithms of its predicted attribute probabilities. The independent CBM trains its head on annotated attributes and uses the Stage-1 recognizer's probabilities at test time. For each of these two CBM variants, we choose a linear head or a two-layer MLP with 256 hidden units using mean validation accuracy over the \npcNSeeds{} seeds.

\paragraph{Tests.} We modify attribute inputs after each model has encoded the image.
We use the same randomly selected group indices for every model, with three draws for each of \npcNSeeds{} seeds.
A half-group test selects the nearest integer to $K/2$, rounding ties to the even integer.
Thus, it withholds or corrects two of CelebA's five groups; the other benchmarks have even $K$.

\paragraph{Missing attributes.} We withhold half of the attribute groups. NPC assigns weight one to every value in a withheld group, which sums out that group. CBMs replace withheld inputs with mean attribute scores computed on the training split.

\paragraph{Corrections.} We replace half or all of the attribute groups using annotations, including groups whose predicted labels are already correct. NPC assigns weight one to each annotated value and zero to other values. The independent CBM uses the annotated values as a probability distribution, assigning equal probability when several values are listed. Following \citet{koh2020cbm}, the joint and sequential CBMs replace each score with its 95th percentile if the annotation includes that value, and its 5th percentile otherwise. Both CBMs estimate these percentiles on the training split.

\paragraph{Correction targets.} On CUB-200 and CelebA, NPC and the sequential and independent CBMs use class-level annotations, while the joint CBM uses per-image annotations, matching their training targets.
CUB-200's joint CBM also uses the attribute vocabulary described in Appendix~\ref{app:baselines}.
All models use the provided dataset annotations on the remaining benchmarks.

\paragraph{Reference split check.} We also evaluate the joint CBM using validation data for its replacement statistics, keeping its checkpoints, test images, and group masks fixed. For the settings in Table~\ref{tab:cbm_variants}, switching from validation to training statistics changes mean accuracy by less than 0.4 percentage points on every benchmark except AwA2. On AwA2, accuracy falls by 2.30 points after half correction and 1.43 points after full correction; half-missing accuracy changes by 0.09 points. These changes leave the comparisons below unchanged.

\begin{table}[h]

\centering\small
\caption{Class accuracy (\%) with the original predictions, half of the groups missing, and half or all groups corrected using annotations. CBM replacement statistics use training data. Correction includes groups already predicted correctly. Half denotes the rounding rule in the text. Lookup predictors use the retained annotated or predicted values. Means over three draws for each of \npcNSeeds{} seeds.}
\label{tab:cbm_variants}
\setlength{\tabcolsep}{3.5pt}
\begin{tabular}{lcccccccc}
\toprule
& \multicolumn{4}{c}{MNIST-Add} & \multicolumn{4}{c}{GTSRB}\\
\cmidrule(lr){2-5}\cmidrule(lr){6-9}
& Original & \shortstack{Half\\missing} & \shortstack{Half\\corrected} & \shortstack{All\\corrected} & Original & \shortstack{Half\\missing} & \shortstack{Half\\corrected} & \shortstack{All\\corrected}\\
\midrule
NPC (ours) & \npcBvCleanNpcMnist & \npcBvMissNpcMnist & \npcBvHalfNpcMnist & \npcBvCorrNpcMnist & \npcBvCleanNpcGtsrb & \npcBvMissNpcGtsrb & \npcBvHalfNpcGtsrb & \npcBvCorrNpcGtsrb\\
Joint CBM & \npcBvCleanJointMnist & \npcBvMissJointMnist & \npcBvHalfJointMnist & \npcBvCorrJointMnist & \npcBvCleanJointGtsrb & \npcBvMissJointGtsrb & \npcBvHalfJointGtsrb & \npcBvCorrJointGtsrb\\
Sequential CBM & \npcBvCleanSeqMnist & \npcBvMissSeqMnist & \npcBvHalfSeqMnist & \npcBvCorrSeqMnist & \npcBvCleanSeqGtsrb & \npcBvMissSeqGtsrb & \npcBvHalfSeqGtsrb & \npcBvCorrSeqGtsrb\\
Independent CBM & \npcBvCleanIndMnist & \npcBvMissIndMnist & \npcBvHalfIndMnist & \npcBvCorrIndMnist & \npcBvCleanIndGtsrb & \npcBvMissIndGtsrb & \npcBvHalfIndGtsrb & \npcBvCorrIndGtsrb\\
\midrule
Lookup, annotations &  & \npcBvCeilMnist &  &  &  & \npcBvCeilGtsrb &  & \\
Lookup, predictions &  & \npcBvCeilRecMnist &  &  &  & \npcBvCeilRecGtsrb &  & \\
\midrule
& \multicolumn{4}{c}{AwA2} & \multicolumn{4}{c}{CelebA}\\
\cmidrule(lr){2-5}\cmidrule(lr){6-9}
& Original & \shortstack{Half\\missing} & \shortstack{Half\\corrected} & \shortstack{All\\corrected} & Original & \shortstack{Half\\missing} & \shortstack{Half\\corrected} & \shortstack{All\\corrected}\\
\midrule
NPC (ours) & \npcBvCleanNpcAwa & \npcBvMissNpcAwa & \npcBvHalfNpcAwa & \npcBvCorrNpcAwa & \npcBvCleanNpcCeleba & \npcBvMissNpcCeleba & \npcBvHalfNpcCeleba & \npcBvCorrNpcCeleba\\
Joint CBM & \npcBvCleanJointAwa & \npcBvMissJointAwa & \npcBvHalfJointAwa & \npcBvCorrJointAwa & \npcBvCleanJointCeleba & \npcBvMissJointCeleba & \npcBvHalfJointCeleba & \npcBvCorrJointCeleba\\
Sequential CBM & \npcBvCleanSeqAwa & \npcBvMissSeqAwa & \npcBvHalfSeqAwa & \npcBvCorrSeqAwa & \npcBvCleanSeqCeleba & \npcBvMissSeqCeleba & \npcBvHalfSeqCeleba & \npcBvCorrSeqCeleba\\
Independent CBM & \npcBvCleanIndAwa & \npcBvMissIndAwa & \npcBvHalfIndAwa & \npcBvCorrIndAwa & \npcBvCleanIndCeleba & \npcBvMissIndCeleba & \npcBvHalfIndCeleba & \npcBvCorrIndCeleba\\
\midrule
Lookup, annotations &  & \npcBvCeilAwa &  &  &  & \npcBvCeilCeleba &  & \\
Lookup, predictions &  & \npcBvCeilRecAwa &  &  &  & \npcBvCeilRecCeleba &  & \\
\midrule
& \multicolumn{4}{c}{CUB-200} & \multicolumn{4}{c}{SUN}\\
\cmidrule(lr){2-5}\cmidrule(lr){6-9}
& Original & \shortstack{Half\\missing} & \shortstack{Half\\corrected} & \shortstack{All\\corrected} & Original & \shortstack{Half\\missing} & \shortstack{Half\\corrected} & \shortstack{All\\corrected}\\
\midrule
NPC (ours) & \npcBvCleanNpcCub & \npcBvMissNpcCub & \npcBvHalfNpcCub & \npcBvCorrNpcCub & \npcBvCleanNpcSun & \npcBvMissNpcSun & \npcBvHalfNpcSun & \npcBvCorrNpcSun\\
Joint CBM & \npcBvCleanJointCub & \npcBvMissJointCub & \npcBvHalfJointCub & \npcBvCorrJointCub & \npcBvCleanJointSun & \npcBvMissJointSun & \npcBvHalfJointSun & \npcBvCorrJointSun\\
Sequential CBM & \npcBvCleanSeqCub & \npcBvMissSeqCub & \npcBvHalfSeqCub & \npcBvCorrSeqCub & \npcBvCleanSeqSun & \npcBvMissSeqSun & \npcBvHalfSeqSun & \npcBvCorrSeqSun\\
Independent CBM & \npcBvCleanIndCub & \npcBvMissIndCub & \npcBvHalfIndCub & \npcBvCorrIndCub & \npcBvCleanIndSun & \npcBvMissIndSun & \npcBvHalfIndSun & \npcBvCorrIndSun\\
\midrule
Lookup, annotations &  & \npcBvCeilCub &  &  &  & \npcBvCeilSun &  & \\
Lookup, predictions &  & \npcBvCeilRecCub &  &  &  & \npcBvCeilRecSun &  & \\
\bottomrule
\end{tabular}
\end{table}

\paragraph{Results.} The rankings depend on both the dataset and the query (Table~\ref{tab:cbm_variants}). NPC has higher accuracy than the joint CBM after full correction on every benchmark except CelebA. The joint CBM has higher accuracy with half the groups missing on those same benchmarks. CelebA reverses both comparisons.

On CUB-200, NPC offers a favorable tradeoff across three settings: unmodified attribute predictions, half the groups missing, and full correction. The joint CBM has higher mean accuracy in the first two settings. When all groups are replaced using annotations, NPC achieves \npcBvCorrNpcCub\% accuracy, compared with \npcBvCorrJointCub\% for the joint CBM. The sequential and independent CBMs have higher accuracy after full correction, but lower accuracy than both NPC and the joint CBM when all predicted attributes are available and when half the groups are missing.

With half the groups missing, NPC also has higher mean accuracy than both the sequential and independent CBMs on CelebA, CUB-200, and SUN.

\paragraph{Class prediction from observed attributes.} To assess how informative the retained attributes are, we evaluate two lookup predictors built from training annotations. One uses the retained test annotations; the other uses the recognizer's most likely attribute values. Both predict the most frequent class among training examples with the fewest mismatching retained groups. For the annotation lookup, a group matches when the two annotations list the same values. For the prediction lookup, it matches when the predicted value is included in the training annotation.

Both lookups use NPC's annotation targets. We sample the withheld groups separately, using the same fraction as in the model comparisons. The annotation lookup is more accurate on AwA2, CelebA, CUB-200, and SUN, indicating that errors in retained attribute predictions contribute to this baseline's loss of accuracy. The lookup accuracies are empirical references, not upper bounds.

\paragraph{Inferring attributes without an image.}
The circuit models dependencies between attributes, so it can predict missing attributes from observed ones without an image.
The tested CBM class heads do not define this query.
We supply the observed groups from each test image's annotation and marginalize the hidden groups, using the same group-count rule as above.
One backward pass gives each hidden group's posterior (Theorem~\ref{thm:gen_tractable}).
The baseline always predicts that group's most frequent value in the training annotations.

A prediction is correct if its most likely value belongs to the annotated set.
Because frequent values can dominate this accuracy, we also report balanced accuracy.
For each group, we average recall over values present in the evaluated annotations, then average over groups.
A value's recall is the fraction of inputs that permit that value on which the model predicts it.
This definition accommodates annotations with several allowed values.

\begin{table}[h]

\centering\small
\caption{Attribute prediction from observed annotations without an image. Each cell gives accuracy / balanced accuracy (\%). Half of the groups are hidden, with the rounding rule stated above. Means over three draws and \npcNSeeds{} seeds.}
\label{tab:attr_noimage}
\setlength{\tabcolsep}{4pt}
\begin{tabular}{lcccccc}
\toprule
& MNIST-Add & GTSRB & AwA2 & CelebA & CUB-200 & SUN\\
\midrule
circuit & \npcBaCircMnist / \npcBaBalCircMnist & \npcBaCircGtsrb / \npcBaBalCircGtsrb & \npcBaCircAwa / \npcBaBalCircAwa & \npcBaCircCeleba / \npcBaBalCircCeleba & \npcBaCircCub / \npcBaBalCircCub & \npcBaCircSun / \npcBaBalCircSun\\
most frequent value & \npcBaPriorMnist / \npcBaBalPriorMnist & \npcBaPriorGtsrb / \npcBaBalPriorGtsrb & \npcBaPriorAwa / \npcBaBalPriorAwa & \npcBaPriorCeleba / \npcBaBalPriorCeleba & \npcBaPriorCub / \npcBaBalPriorCub & \npcBaPriorSun / \npcBaBalPriorSun\\
\bottomrule
\end{tabular}
\end{table}

On MNIST-Add, the two digits are independent, so both predictors are near chance.
On the remaining benchmarks, the circuit has higher mean accuracy and balanced accuracy.
For example, balanced accuracy is \npcBaBalCircGtsrb\% versus \npcBaBalPriorGtsrb\% on GTSRB and \npcBaBalCircCub\% versus \npcBaBalPriorCub\% on CUB-200.
Thus, the trained circuit uses observed attributes to improve predictions of missing ones on these benchmarks.

\section{Calibration and the effect of Stage 3 on the circuit}
\label{app:calib_stage3}

We use the checkpoints from Table~\ref{tab:objective} to evaluate different inference rules on the same models. On CUB-200 and SUN these differ from the checkpoints in Table~\ref{tab:accuracy} (Appendix~\ref{app:objective}).

\paragraph{Calibration.}
Table~\ref{tab:calib} reports top-label expected calibration error (ECE) using 15 equal-width confidence bins.
ECE averages the absolute difference between accuracy and mean predicted confidence in each bin, weighted by its share of test inputs.
We evaluate each method's uncalibrated probabilities and probabilities after temperature scaling.
For each trained model and inference rule, we fit one positive temperature on validation data by minimizing class negative log-likelihood.
At test time, we divide the class log probabilities by this temperature and apply softmax.
This changes confidence without changing the predicted class.
The table compares generative and discriminative inference on our model, and discriminative inference on a model trained with that objective.
On CUB-200 and SUN, the sampled inference uses the counts in Table~\ref{tab:accuracy}, with one Monte Carlo seed per trained model.

\begin{table}[h]

\centering\small
\caption{Test ECE (\%) before / after validation-fitted temperature scaling, averaged over three training seeds.
Our model uses the generative objective.
Discriminative inference is enumerated on the four small-$K$ benchmarks and sampled on CUB-200 and SUN.}
\label{tab:calib}
\setlength{\tabcolsep}{2.5pt}
\begin{tabular}{lcccccc}
\toprule
& MNIST-Add & GTSRB & AwA2 & CelebA & CUB-200 & SUN\\
\midrule
our model, Gen & \npcCalGenRawMnist{} / \npcCalGenTempMnist & \npcCalGenRawGtsrb{} / \npcCalGenTempGtsrb & \npcCalGenRawAwa{} / \npcCalGenTempAwa & \npcCalGenRawCeleba{} / \npcCalGenTempCeleba & \npcCalGenRawCub{} / \npcCalGenTempCub & \npcCalGenRawSun{} / \npcCalGenTempSun\\
our model, Disc & \npcCalDiscRawMnist{} / \npcCalDiscTempMnist & \npcCalDiscRawGtsrb{} / \npcCalDiscTempGtsrb & \npcCalDiscRawAwa{} / \npcCalDiscTempAwa & \npcCalDiscRawCeleba{} / \npcCalDiscTempCeleba & \npcCalDiscRawCub{} / \npcCalDiscTempCub & \npcCalDiscRawSun{} / \npcCalDiscTempSun\\
Disc-trained model, Disc & \npcCalOwnRawMnist{} / \npcCalOwnTempMnist & \npcCalOwnRawGtsrb{} / \npcCalOwnTempGtsrb & \npcCalOwnRawAwa{} / \npcCalOwnTempAwa & \npcCalOwnRawCeleba{} / \npcCalOwnTempCeleba & \npcCalOwnRawCub{} / \npcCalOwnTempCub & \npcCalOwnRawSun{} / \npcCalOwnTempSun\\
\bottomrule
\end{tabular}
\end{table}

With training and inference matched, temperature scaling gives similar ECE on MNIST-Add, GTSRB, and CelebA. Generative ECE is somewhat higher on AwA2 and CUB-200; for CUB-200 it is \npcCalGenTempCub\% versus \npcCalOwnTempCub\%. SUN has a larger gap: \npcCalGenTempSun\% versus \npcCalOwnTempSun\%. These comparisons use the first and third rows of Table~\ref{tab:calib}.

Before calibration, generative probabilities are strongly underconfident on CUB-200 and SUN. Stage~3 uses a learned positive scale on the log scores there, while the reported probabilities use unit scale (Appendix~\ref{app:stage3}). Omitting that scale may contribute to the underconfidence. Temperature scaling reduces our ECE from \npcCalGenRawCub\% to \npcCalGenTempCub\% on CUB-200 and from \npcCalGenRawSun\% to \npcCalGenTempSun\% on SUN.

To isolate the change in inference, the first two rows instead apply both rules to our generatively trained models. Before temperature scaling, generative ECE is lower on every benchmark except SUN. After scaling, it is lower on AwA2 and CUB-200, similar on MNIST-Add and GTSRB, slightly higher on CelebA, and substantially higher on SUN.

\paragraph{Effect of reweighting.}
Generative inference weights attribute assignments by $q_\omega(a\mid x)\propto\tilde P_\omega(a)\pi(a\mid x)$.
Table~\ref{tab:reweight} compares this distribution with $\pi$ and measures the resulting changes in attributes and classes on the same trained checkpoint.
Attribute accuracy uses per-image annotations, accepting any listed value when an annotation permits several.
This differs from Table~\ref{tab:objective}'s class-summary targets on CUB-200 and CelebA.

\begin{table}[h]

\centering\small
\caption{Reweighting on our trained models; all entries are percentages, averaged over \npcNSeeds{} seeds.
Marginal TV is the mean over groups of $\lVert q_\omega(A_k\mid x)-\pi_k(\cdot\mid x)\rVert_{\mathrm{TV}}$.
Assignment TV is $\lVert q_\omega-\pi\rVert_{\mathrm{TV}}$; class TV is $\lVert h^{\mathrm{gen}}-h^{\mathrm{disc}}\rVert_{\mathrm{TV}}$.
The final two rows give class accuracy only on inputs where the methods disagree; n/a means no such inputs.
On CUB-200 and SUN, TV estimates use \npcRwDrawsSun{} draws per input, while decision comparisons use Table~\ref{tab:accuracy}'s sample counts.}
\label{tab:reweight}
\setlength{\tabcolsep}{4pt}
\begin{tabular}{lcccccc}
\toprule
& MNIST-Add & GTSRB & AwA2 & CelebA & CUB-200 & SUN\\
\midrule
Marginal TV & \npcRwTvMnist & \npcRwTvGtsrb & \npcRwTvAwa & \npcRwTvCeleba & \npcRwTvCub & \npcRwTvSun\\
Assignment TV (bound) & \npcRwJointTvMnist & \npcRwJointTvGtsrb & \npcRwJointTvAwa & \npcRwJointTvCeleba & \npcRwJointTvCub & \npcRwJointTvSun\\
Attribute accuracy, $\pi$ & \npcRwAttrPiMnist & \npcRwAttrPiGtsrb & \npcRwAttrPiAwa & \npcRwAttrPiCeleba & \npcRwAttrPiCub & \npcRwAttrPiSun\\
Attribute accuracy, $q_\omega$ & \npcRwAttrQMnist & \npcRwAttrQGtsrb & \npcRwAttrQAwa & \npcRwAttrQCeleba & \npcRwAttrQCub & \npcRwAttrQSun\\
\midrule
Class TV & \npcRwPredTvMnist & \npcRwPredTvGtsrb & \npcRwPredTvAwa & \npcRwPredTvCeleba & \npcRwPredTvCub & \npcRwPredTvSun\\
Class disagreement & \npcRwDisMnist & \npcRwDisGtsrb & \npcRwDisAwa & \npcRwDisCeleba & \npcRwDisCub & \npcRwDisSun\\
Accuracy on disagreements, Gen & \npcRwGenRightMnist & n/a & \npcRwGenRightAwa & \npcRwGenRightCeleba & \npcRwGenRightCub & \npcRwGenRightSun\\
Accuracy on disagreements, Disc & \npcRwDiscRightMnist & n/a & \npcRwDiscRightAwa & \npcRwDiscRightCeleba & \npcRwDiscRightCub & \npcRwDiscRightSun\\
\bottomrule
\end{tabular}
\end{table}

The marginal changes are smallest on MNIST-Add and GTSRB and largest on AwA2.
Mean attribute accuracy is unchanged or higher to the reported precision on every benchmark.
On these generatively trained models, class accuracy is similar under the two inference rules on MNIST-Add, GTSRB, and CelebA, and higher with generative inference on AwA2, CUB-200, and SUN (Table~\ref{tab:objective}). Table~\ref{tab:reweight} shows the corresponding changes in class decisions. On inputs where the rules disagree, generative inference is more accurate on AwA2, CUB-200, and SUN, while discriminative inference is slightly more accurate on CelebA.

\paragraph{How far apart the two inferences can be.} Both inferences apply the same conditional $P_\omega(Y\mid a)$, the generative one under $q_\omega$ and the discriminative one under $\pi$. So for every input $x$,
\begin{equation}
\begin{aligned}
\bigl\lVert h^{\textnormal{gen}}(\cdot\mid x) - h^{\textnormal{disc}}(\cdot\mid x)\bigr\rVert_{\mathrm{TV}}
&= \tfrac12\sum_y\Bigl|\sum_a \bigl(q_\omega(a\mid x)-\pi(a\mid x)\bigr)P_\omega(y\mid a)\Bigr|\\
&\le \tfrac12\sum_a\bigl|q_\omega(a\mid x)-\pi(a\mid x)\bigr|
= \bigl\lVert q_\omega(\cdot\mid x) - \pi(\cdot\mid x)\bigr\rVert_{\mathrm{TV}},
\end{aligned}
\label{eq:rw_bound}
\end{equation}
The inequality follows from the triangle inequality and $\sum_yP_\omega(y\mid a)=1$.
Let $d(x)=\lVert q_\omega(\cdot\mid x)-\pi(\cdot\mid x)\rVert_{\mathrm{TV}}$.
Each class probability changes by at most $d(x)$, so the predicted class is unchanged whenever the discriminative top-two probability gap exceeds $2d(x)$.
This condition holds on \npcRwCertMnist\% of MNIST-Add inputs and \npcRwCertGtsrb\% of GTSRB inputs, where we evaluate both distributions by enumeration.

The full-assignment distance can be large even when individual marginals are close, because it also reflects changes in attribute dependencies.
It can also overstate the change in class probabilities: redistributing probability between assignments with the same class conditional does not change the class prediction.
Table~\ref{tab:reweight} shows nearly equal mean assignment and class TV on MNIST-Add and GTSRB, but larger assignment TV on the remaining benchmarks. Thus the bound can overstate how much reweighting changes class probabilities.
SUN's small discriminative margins make its class predictions sensitive to changes in probabilities; the median top-two gap is \npcRwMarginMedSun.

For CUB-200 and SUN, we estimate the TV quantities and margins using \npcRwDrawsSun{} samples per input from $\pi$.
We use the bounded identity
\[
d(x)=\mathbb E_{A\sim\pi(\cdot\mid x)}
\left[\left(1-\frac{\tilde P_\omega(A)}{Z_\omega(x)}\right)_+\right],
\qquad (z)_+=\max(z,0).
\]
The resulting estimates describe the bound empirically; they are not exact per-input certificates.
The separate decision comparisons in Table~\ref{tab:reweight} use the smaller sample budgets from Table~\ref{tab:accuracy}.

\paragraph{Joint modeling after Stage 3.} Stage~2 first fits the joint to attribute vectors sampled from the recognizer and their class labels, then minimizes class cross-entropy. Stage~3 trains both modules for classification while retaining attribute supervision (Appendix~\ref{app:stage3}). On CUB-200 and SUN, our generative class loss also uses a learned positive scale on the log scores (Appendix~\ref{app:objective}). The circuit's structure and nonnegative parameters preserve a joint distribution $P_\omega(A,Y)$ after normalization. Generative inference is the class posterior of this joint under the recognizer's soft evidence. Marginal and conditional queries remain exactly computable, although classification training can change how well the joint fits the data.

We measure this change using test annotations. Let $S(x)$ contain the attribute assignments allowed by the annotation of $x$, and let $y(x)$ be its class. Table~\ref{tab:stage3} reports the mean log probabilities of $A\in S(x)$, of this event together with $Y=y(x)$, and of $Y=y(x)$ conditional on $A\in S(x)$. All probabilities use the normalized circuit. When an annotation permits several assignments, we sum their probabilities. These scores compare the probability assigned to the same held-out annotations before and after Stage~3. Similar averages do not establish that the joint is unchanged or close to the true distribution.

We also test class prediction with half of the attribute groups withheld, using the protocol in Appendix~\ref{app:benefits}. Every model uses generative inference in this test. The Stage-2 model uses the Stage-1 recognizer, and each Stage-3 model uses its own fine-tuned recognizer. For each seed, all three Stage-3 runs start from the same Stage-2 checkpoint.

\begin{table}[h]

\centering\small
\caption{Test log-likelihoods and class accuracy before and after Stage 3. $S(x)$ is the set of attribute assignments allowed by the test annotation, and $y(x)$ is its class. Log-likelihoods are averaged over test inputs and reported in nats. Class accuracy (\%) is measured with half the attribute groups withheld. Results are averaged over \npcNSeeds{} seeds. Training by enumeration is infeasible on CUB-200 and SUN (n/a).}
\label{tab:stage3}
\setlength{\tabcolsep}{3.5pt}
\begin{tabular}{lcccccc}
\toprule
& MNIST-Add & GTSRB & AwA2 & CelebA & CUB-200 & SUN\\
\midrule
\multicolumn{7}{l}{$\log P_\omega(A\in S(x))$}\\
\quad Stage 2 only & \npcJtLlStageTwoMnist & \npcJtLlStageTwoGtsrb & \npcJtLlStageTwoAwa & \npcJtLlStageTwoCeleba & \npcJtLlStageTwoCub & \npcJtLlStageTwoSun\\
\quad + Stage 3, ours & \npcJtLlOursMnist & \npcJtLlOursGtsrb & \npcJtLlOursAwa & \npcJtLlOursCeleba & \npcJtLlOursCub & \npcJtLlOursSun\\
\quad + Stage 3, Disc-Enum & \npcJtLlEnumMnist & \npcJtLlEnumGtsrb & \npcJtLlEnumAwa & \npcJtLlEnumCeleba & \npcJtLlEnumCub & \npcJtLlEnumSun\\
\quad + Stage 3, Disc-MC & \npcJtLlSampMnist & \npcJtLlSampGtsrb & \npcJtLlSampAwa & \npcJtLlSampCeleba & \npcJtLlSampCub & \npcJtLlSampSun\\
\midrule
\multicolumn{7}{l}{$\log P_\omega(A\in S(x), Y{=}y(x))$}\\
\quad Stage 2 only & \npcJtLjStageTwoMnist & \npcJtLjStageTwoGtsrb & \npcJtLjStageTwoAwa & \npcJtLjStageTwoCeleba & \npcJtLjStageTwoCub & \npcJtLjStageTwoSun\\
\quad + Stage 3, ours & \npcJtLjOursMnist & \npcJtLjOursGtsrb & \npcJtLjOursAwa & \npcJtLjOursCeleba & \npcJtLjOursCub & \npcJtLjOursSun\\
\quad + Stage 3, Disc-Enum & \npcJtLjEnumMnist & \npcJtLjEnumGtsrb & \npcJtLjEnumAwa & \npcJtLjEnumCeleba & \npcJtLjEnumCub & \npcJtLjEnumSun\\
\quad + Stage 3, Disc-MC & \npcJtLjSampMnist & \npcJtLjSampGtsrb & \npcJtLjSampAwa & \npcJtLjSampCeleba & \npcJtLjSampCub & \npcJtLjSampSun\\
\midrule
\multicolumn{7}{l}{$\log P_\omega(Y{=}y(x)\mid A\in S(x))$}\\
\quad Stage 2 only & \npcJtLcStageTwoMnist & \npcJtLcStageTwoGtsrb & \npcJtLcStageTwoAwa & \npcJtLcStageTwoCeleba & \npcJtLcStageTwoCub & \npcJtLcStageTwoSun\\
\quad + Stage 3, ours & \npcJtLcOursMnist & \npcJtLcOursGtsrb & \npcJtLcOursAwa & \npcJtLcOursCeleba & \npcJtLcOursCub & \npcJtLcOursSun\\
\quad + Stage 3, Disc-Enum & \npcJtLcEnumMnist & \npcJtLcEnumGtsrb & \npcJtLcEnumAwa & \npcJtLcEnumCeleba & \npcJtLcEnumCub & \npcJtLcEnumSun\\
\quad + Stage 3, Disc-MC & \npcJtLcSampMnist & \npcJtLcSampGtsrb & \npcJtLcSampAwa & \npcJtLcSampCeleba & \npcJtLcSampCub & \npcJtLcSampSun\\
\midrule
\multicolumn{7}{l}{class accuracy, half of the groups unobserved}\\
\quad Stage 2 only & \npcJtMissStageTwoMnist & \npcJtMissStageTwoGtsrb & \npcJtMissStageTwoAwa & \npcJtMissStageTwoCeleba & \npcJtMissStageTwoCub & \npcJtMissStageTwoSun\\
\quad + Stage 3, ours & \npcJtMissOursMnist & \npcJtMissOursGtsrb & \npcJtMissOursAwa & \npcJtMissOursCeleba & \npcJtMissOursCub & \npcJtMissOursSun\\
\quad + Stage 3, Disc-Enum & \npcJtMissEnumMnist & \npcJtMissEnumGtsrb & \npcJtMissEnumAwa & \npcJtMissEnumCeleba & \npcJtMissEnumCub & \npcJtMissEnumSun\\
\quad + Stage 3, Disc-MC & \npcJtMissSampMnist & \npcJtMissSampGtsrb & \npcJtMissSampAwa & \npcJtMissSampCeleba & \npcJtMissSampCub & \npcJtMissSampSun\\
\bottomrule
\end{tabular}
\end{table}

After our Stage~3, joint annotation log probability is nearly unchanged on MNIST-Add, GTSRB, and AwA2, improves on CelebA, and decreases on CUB-200 and SUN. The decrease is larger than with the sampled objective on CUB-200 and smaller on SUN. Attribute-event log probability follows the same pattern except on AwA2, where it decreases. There, improved conditional class log probability offsets the lower attribute probability, leaving the joint score nearly unchanged. Conditional class log probability also improves on CelebA and CUB-200, remains nearly unchanged on MNIST-Add and GTSRB, and decreases on SUN. These results show that class fine-tuning can improve the class conditional while reducing attribute fit; it does not guarantee better joint likelihood.

With half of the groups withheld, class accuracy rises after our Stage~3 on AwA2, CUB-200, and SUN, and remains within about one percentage point of Stage~2 on MNIST-Add, GTSRB, and CelebA. Thus partial-evidence classification is retained or improved in these tests. The sampled objective gives higher accuracy in this test on CUB-200 and SUN, while our objective gives higher accuracy with all groups observed (Table~\ref{tab:accuracy}). Without an image, the trained circuit predicts hidden attributes better than their most frequent training values on every benchmark except MNIST-Add (Table~\ref{tab:attr_noimage}). Both methods stay near chance on MNIST-Add, where the two digits are independent. These results support the joint's continued usefulness for both queries after class fine-tuning.

\paragraph{Adapting a pretrained NPC to generative inference.}
A user may need to apply generative inference to an NPC already trained with discriminative inference.
We test whether brief fine-tuning can recover the mismatch loss in Table~\ref{tab:objective} without repeating pretraining.
AwA2 has the largest loss from switching its enumeration-trained model to generative inference among the benchmarks where enumeration is feasible.
Starting from the \npcNSeeds{} AwA2 models trained with enumerated discriminative inference, we fine-tune both modules with our objective for 10 epochs, compared with 150 epochs for a full Stage~3.
The learning rates are $5\times10^{-6}$ for the recognizer and $5\times10^{-5}$ for the circuit, with attribute-loss weight one.
We select the epoch by validation accuracy under generative inference.
Mean test accuracy rises from \npcObjEnumAwa\% to \npcFtTenGen\%, close to the \npcObjExactAwa\% obtained when Stage~3 uses our objective from the start.
On AwA2, this short fine-tuning recovers most of the mismatch loss without repeating Stages~1 and~2.

\paragraph{Limitations and next steps.}
NPC has lower classification accuracy than the DNN and joint CBM on AwA2, CelebA, CUB-200, and SUN.
The generative approximation is also less accurate than matched enumerated inference on AwA2.
Which NPC training and inference pair works best depends on the dataset, and switching inference after training can reduce accuracy.
Calibration remains weak on SUN even after validation-fitted temperature scaling.
The original annotation-based bound has a mean above one on AwA2, CelebA, CUB-200, and SUN; the tighter form is below one on AwA2 and CUB-200 as well as MNIST-Add and GTSRB. Both use unknown data distributions, so they do not by themselves provide a test-time error flag (Appendix~\ref{app:bound_eval}).

One direction is to train the circuit on annotated attributes as well as recognizer predictions.
This would expose the circuit during training to the annotations used in correction queries.
Whether it improves correction without sacrificing image classification requires evaluation.
Learning the circuit structure could also improve how it models attribute dependencies.
To use the bound for error detection, we need estimates of attribute error without test annotations and of circuit error beyond the assignments observed in validation data.
A further application is to use the tractable attribute posteriors to choose which missing attribute to request from a user.

\section{Class-loss scale controls}
\label{app:scale_control}

\paragraph{Purpose.} We test how learning the class-loss scale affects each NPC method on CUB-200 and SUN.
A positive scale leaves the predicted class unchanged for fixed model parameters, but changes the gradients during training and the balance between class and attribute supervision.

\paragraph{Protocol.} We compare the generative and sampled discriminative objectives with either a fixed scale $\rho=1$ or a learned scale $\rho=e^t$, initialized at $t=0$.
Each learned-scale run fits its own scalar.
For each dataset and each of seeds 42, 43, and 44, all four conditions start from the same saved Stage-1 recognizer and Stage-2 circuit, including the learned CUB-200 class prior.
Stage~2 is held fixed and retains its original scale policy; this comparison tests scaling during Stage~3.
The sampled class loss is cross-entropy on $\rho\log\widehat h_{\rm disc}(x)$, where $\widehat h_{\rm disc}$ averages the class probabilities over ten sampled attribute assignments.
The scale is applied after this average.

All conditions use the same architecture, preprocessing, attribute targets, learning rates, and 150-epoch Stage-3 schedule from Appendix~\ref{app:exp_details}.
The attribute-loss weight is one, and the learned scale uses the circuit learning rate.
Data order and augmentation use the same per-epoch random seed across the four conditions; sampling uses a separate generator.
Each run selects its checkpoint by validation accuracy under its training inference rule, using ten draws for the sampled method.
Test evaluation uses 113 draws on CUB-200 and 129 on SUN. For each trained sampled model, we average test accuracy over MC seeds 42--44.
The learned-scale rows of Table~\ref{tab:scale_control} supply the NPC accuracies in Table~\ref{tab:accuracy} for these two datasets.

% Generated by experiments/paper1/summarize_e15_loss_scale.py.
\begin{table}[ht]
\centering
\small
\caption{Matched class-loss scale controls. Test accuracy (\%) and paired Gen minus Disc-MC difference (percentage points), mean $\pm$ sample standard deviation over three training seeds. Both methods use the stated Stage-3 scale policy and the same pretrained checkpoints within each seed. For each Disc-MC model, we first average test accuracy over three sampling seeds.}
\label{tab:scale_control}
\begin{tabular}{llrrr}
\toprule
Dataset & Scale policy & Gen & Disc-MC & Paired difference \\
\midrule
CUB-200 & Fixed $\rho=1$ & 68.39 $\pm$ 1.66 & 69.45 $\pm$ 1.84 & -1.06 $\pm$ 0.27 \\
CUB-200 & Learned $\rho$ & 78.16 $\pm$ 1.00 & 77.24 $\pm$ 1.15 & 0.93 $\pm$ 1.36 \\
SUN & Fixed $\rho=1$ & 12.68 $\pm$ 3.05 & 14.33 $\pm$ 2.76 & -1.65 $\pm$ 0.48 \\
SUN & Learned $\rho$ & 30.98 $\pm$ 1.17 & 27.79 $\pm$ 1.89 & 3.19 $\pm$ 0.72 \\
\bottomrule
\end{tabular}
\end{table}

% Generated from the complete paired comparisons; differences are percentage points.
\paragraph{Results.} Learning the scale increases mean Gen accuracy by $\npcScaleCubGenEffect$ percentage points on CUB-200 and $\npcScaleSunGenEffect$ on SUN.
For Disc-MC, the corresponding changes are $\npcScaleCubDiscEffect$ and $\npcScaleSunDiscEffect$ points.
At unit scale, the mean Gen minus Disc-MC difference is $\npcScaleCubUnitGap$ points on CUB-200 and $\npcScaleSunUnitGap$ on SUN.
With both scales learned, the CUB-200 difference changes sign across seeds, and Gen is more accurate on SUN for all three seeds.
The selected generative scales range from $\npcScaleCubGenMin$ to $\npcScaleCubGenMax$ on CUB-200 and $\npcScaleSunGenMin$ to $\npcScaleSunGenMax$ on SUN.
The corresponding sampled-model ranges are $\npcScaleCubDiscMin$ to $\npcScaleCubDiscMax$ and $\npcScaleSunDiscMin$ to $\npcScaleSunDiscMax$.

\end{document}